\documentclass[letterpaper]{article} 
\usepackage[preprint]{aaai2027}  
\usepackage[hyphens]{url}  
\usepackage{graphicx} 
\usepackage{natbib}  
\usepackage{caption} 
\usepackage{amsmath,amssymb,amsthm}
\usepackage{algorithm}
\usepackage{algpseudocode}
\usepackage{booktabs}
\usepackage{colortbl}
\definecolor{methodblue}{RGB}{229,241,250}
\definecolor{groupgray}{RGB}{242,244,246}
\newcommand{\ourrow}{\rowcolor{methodblue}}
\newcommand{\grouprow}{\rowcolor{groupgray}}
\newcommand{\upscore}{\ensuremath{\uparrow}}
\newcommand{\downcost}{\ensuremath{\downarrow}}
\newcommand{\yesmark}{\ensuremath{\checkmark}}
\newcommand{\nomark}{\ensuremath{\times}}

\newtheorem{theorem}{Theorem}
\newtheorem{lemma}{Lemma}
\newtheorem{proposition}{Proposition}

\title{Active Rule Discovery for Data Agents via Equality Queries}
\author{%
  Meimei Zhang\textsuperscript{1}\equalcontrib\quad
  Wanru Shao\textsuperscript{2}\equalcontrib\quad
  Xinang Li\textsuperscript{3,4}\equalcontrib\quad
  Lu Li\textsuperscript{5}\\
  Hong Lei\textsuperscript{6}\quad
  Ximing Wen\textsuperscript{6}\quad
  Jinpeng Liu\textsuperscript{2}\quad
  Xuan Zhang\textsuperscript{1}\corresponding%
}
\affiliations{%
  \textsuperscript{1}National University of Singapore\quad
  \textsuperscript{2}Northeastern University\quad
  \textsuperscript{3}University of Southern California\\
  \textsuperscript{4}Google LLC\quad
  \textsuperscript{5}Microsoft Corporation\quad
  \textsuperscript{6}Amazon.com, Inc. and its affiliates%
}

\begin{document}
\maketitle

\begin{abstract}
Data agents can generate several programs to compute a business
metric, yet the programs may agree even when they all misinterpret
the same rule.
We ask how an agent can detect and learn from these errors
when a reconciliation service keeps report totals confidential
and reveals only whether they match.
Our agent swaps values between records to construct pairs of
tables for which every program predicts a tie.
If the service reports unequal totals, the agent uses the hidden
difference as a reference and learns the relative effects of swaps
and single-field edits by testing which combinations cancel.
Across three backbones on tasks adapted from FDABench2 and
BIRD-Interact Lite, our agent improves the blind pass rate
(all 96 comparisons correct) over Cubes with resampling by
0.75 to 4.40 percentage points overall and by 34.22 to 52.38
points when all five initial programs fail.
For additive rules with bounded integer effects up to scale,
these ratios predict ties on equal-sized tables of tested
field combinations, even when a direct query is too large.
\end{abstract}

\section{Introduction}
\label{sec:introduction}

Data agents write and run queries to compute metrics from
structured data~\citep{wang2026fdabench}. An agent may see all the
fields in a table without knowing how a service combines
them. How can it infer the hidden business rule from the
service's replies and apply it to new records?
In a billing audit, for example, the agent sees each trip's
pickup and destination and chooses which batches of trips
to compare. To keep fares confidential, the billing service
reports only whether the two totals match.

Does a trip between airports incur one fee or two? To test
competing fare rules, the agent drafts several queries in
Structured Query Language (SQL). Each draft encodes a
possible rule and predicts whether two batches tie.
Agents favor pairs that split the drafts because either
reply rules out one group~\citep{brancas2024cubes,liang2026askwise}.
If one draft is correct, checking a unanimous prediction
rules out none. Yet in Figure~\ref{fig:teaser}, all drafts count
airport endpoints and predict a tie. An agent that checks
only disagreements skips this pair and misses the extra fee in B.

\noindent\begin{minipage}{\columnwidth}
  \centering
  \includegraphics[width=\columnwidth]{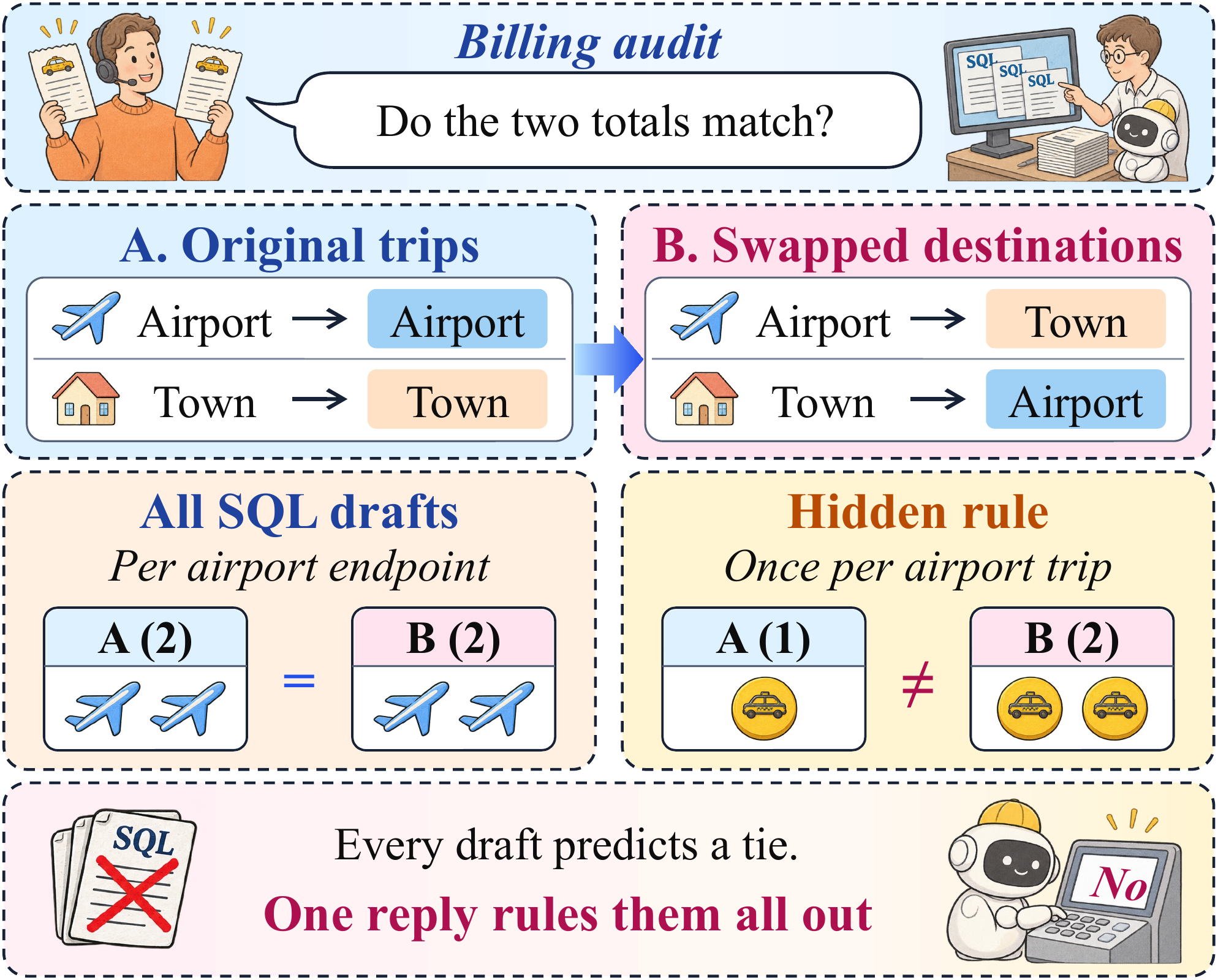}
  \captionof{figure}{Swapping destinations preserves the number of
  airport endpoints, so every draft predicts a tie. The swap
  changes the number of trips subject to the fee from one in A
  to two in B. The service's ``No'' refutes every draft
  without revealing either total.}
  \label{fig:teaser}
\end{minipage}\par

\medskip
We ask how an agent can learn from a mistake shared by every
draft. \emph{Testing a prediction the drafts share can refute
them all at once.} Our agent swaps values between
records so that each draft predicts a tie. If the service
rejects the tie, the agent uses the hidden difference as a
reference. Testing which edits cancel this difference lets
the agent compare new batches without knowing the prices (Figure~\ref{fig:ard-pipeline}).

\begin{itemize}
\item \textbf{We expose errors hidden by agreement.}
In one synthetic audit setting, a surcharge breaks 136 of
the 225 ties predicted by all twelve programs
(Figure~\ref{fig:audit}a).
\item \textbf{We recover relative effects from equality bits.}
In the bounded integer model of Theorem~\ref{thm:ard},
our agent uses at most twice the optimal worst-case
number of calls among deterministic adaptive learners.
\item \textbf{Our agent improves blind pass rates.}
Across two benchmarks and three backbones, gains over
Cubes with resampling range from 0.75 to 4.40 percentage
points overall and from 34.22 to 52.38 points when all
five drafts fail the hidden tests. Resampling leads when a draft passes
(Table~\ref{tab:transfer}, Figure~\ref{fig:pool}).
\end{itemize}

\section{Related Work}
\label{sec:related-work}

\paragraph{Which draft is right?}
To resolve open questions in SQL synthesis~\citep{li2026planpool},
agents can ask about clauses where drafts disagree~\citep{dong2026disguad}.
When answers coincide, new probes can distinguish
language model states~\citep{ma2026hiddenapis} and a new database can
separate SQL queries~\citep{zhong2020suites,klopfenstein2026spotit}.
Cubes favors an even split among drafts~\citep{brancas2024cubes}.
On AmbiQT, AskWise swaps values to separate queries~\citep{liang2026askwise}.
We keep swaps that preserve each draft's total.

\paragraph{What if all drafts are wrong?}
A split leaves some drafts in play after either reply.
A model can reject its own drafts and resample~\citep{han2026r3}.
Testing a proposal against the environment gives an
independent check~\citep{jiang2026lism}.
Our metamorphic test~\citep{chen2018metamorphic} asks whether the
swap preserves the total. Even if drafts disagree on the amount,
one broken tie refutes them all.

\paragraph{What can the agent learn?}
Feedback ranges from token corrections and teacher states
in distillation~\citep{fang2026cord,li2026teacherdirection}
to aggregate scores for revising programs~\citep{yuan2026biowsp}.
To infer a hidden SQL query, agents can use execution results~\citep{khurana2020unmasque}
and business descriptions~\citep{pradhan2026xpose}.
We see neither total, yet a broken tie gives us a nonzero
swap effect against which to measure other edits.

\paragraph{How large is the effect?}
Simulation-based inference uses summaries to estimate hidden
parameters~\citep{zhang2025dimension,zhang2026likelihood}.
An equality bit detects ties without ranking unequal totals~\citep{cohenaddad2026comparison}.
Doubling all fees preserves every tie, so we seek ratios,
as in finite-field search~\citep{heger2015search}.
For bounded integers, each noninteger ratio we find cuts
the next denominator bound by at least half.

\section{Preliminary Study}
\label{sec:preliminary}

A search agent's proposer and solver can agree on a wrong
answer~\citep{chen2026falsefrontiers}. Can more SQL drafts prevent
shared errors? To separate pool size from diversity, as in
dialogue retrieval~\citep{lin2026diversity}, we vary both the number
and form of fare rules.

\begin{figure}[!t]
  \centering
  \includegraphics[width=\columnwidth]{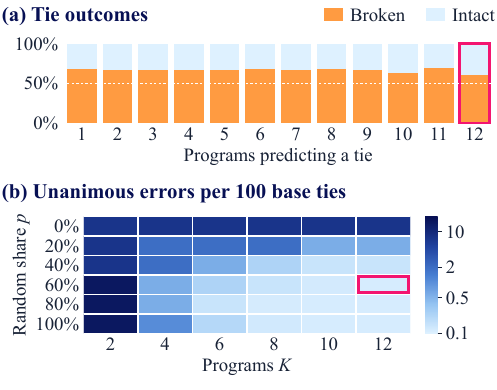}
  \caption{Route-fee audit. (a) Outcomes within each vote count at
  $K=12$, $p=0.6$. (b) Mean unanimous errors per 100 base ties
  (log scale). Pink outlines link the settings. Both panels
  reweight selected pairs with at most eight votes in (a).
  Equal weights give the same rankings in each panel and
  the same rates cited in the text.}
  \label{fig:audit}
\end{figure}

\paragraph{A synthetic audit.}
In each of 40 runs, we sample 50{,}000 independent pairs
of four-trip tables. We draw each pickup $i$ and destination
$j$ independently and uniformly from $\{0,\ldots,5\}$. We keep all 115{,}512 pairs
that tie under fare $i+j$ (\emph{base ties}). A tie breaks when a
one-unit surcharge per trip on nine fixed routes makes the
totals differ.

All 36 settings in Figure~\ref{fig:audit}b use the same pairs.
Of $K$ programs, one charges $i+j$. We assign $i+j+u_i+v_j$
to a fraction $p$ of the $K-1$ alternatives, rounded to the nearest count. We draw the adjustments
independently and uniformly from $\{0,1\}$ once per program
per run. The rest charge $i+(1+\ell)j$ for successive integers
$\ell$ starting at one. Each program votes for a tie if its totals agree.

\paragraph{Errors among unanimous predictions.}
At $K=12$ and $p=0.6$, we have the base fare, seven randomly
adjusted fares and four with different destination weights.
All twelve programs predict a tie on 225 of the 115{,}512
base ties. The surcharge breaks 136 of them (60.4\%,
Figure~\ref{fig:audit}a). An agent that checks only disagreements
misses all 136.

\paragraph{Errors per 100 base ties.}
We divide the number of broken unanimous ties by the number
of base ties in each run and average the resulting rates
across runs (Figure~\ref{fig:audit}b). At $p=0$, every tested $K$ from 2 to 12
gives 7.66 errors per 100 base ties. On a base tie, each
alternative multiplies the difference in destination sums
by $\ell$, so all values of $\ell$ test the same condition.
At $K=12$, random adjustments to all alternatives ($p=1$)
reduce the rate to 0.12 per 100 base ties.

Every program still prices pickup and destination separately.
Swapping destinations preserves both sets of counts, so all
programs predict a tie. The new routes can incur a different
surcharge, exposing a mistake shared by all the programs.

\section{Method}
\label{sec:ard-method}
\begin{figure*}[t]
  \centering
  \includegraphics[width=\textwidth]{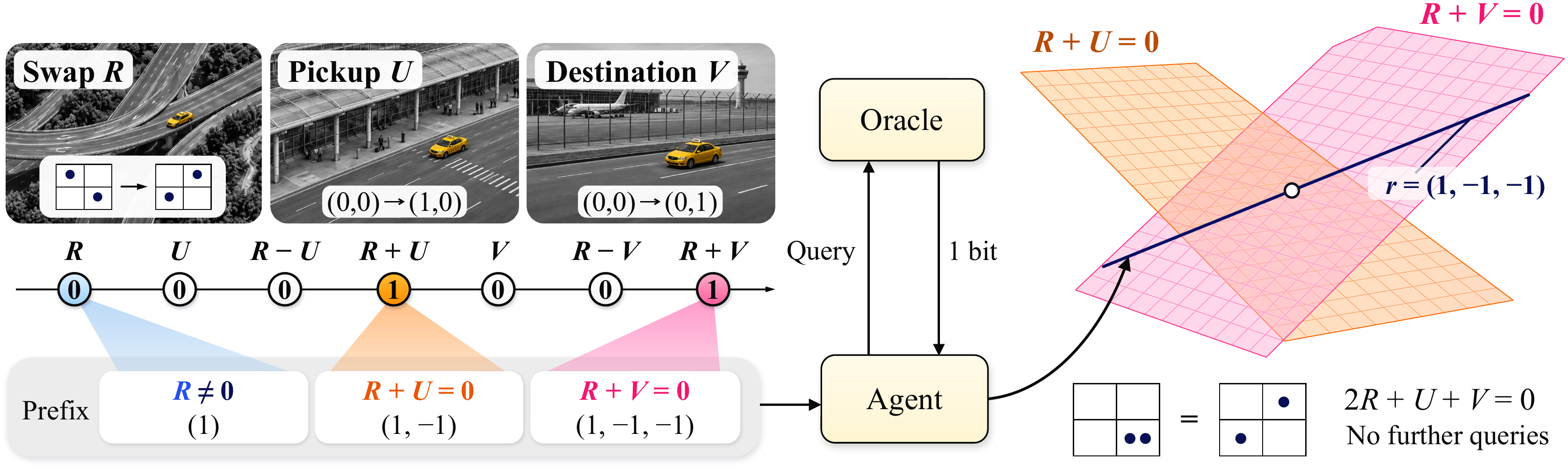}
  \caption{Active rule discovery for the airport fee $f_{ij}=i+j-ij$ ($A=1$, $B=2$).
  Each dot represents a trip, with pickup indexed by row and destination by column.
  We write $R$, $U$, and $V$ for $R_{11}$, $U_1$, and $V_1$.
  A bit of $1$ means the expression above it equals zero.
  The first call refutes all candidates and excludes the origin (open circle).
  Calls 4 and 7 identify two planes whose intersection has direction $r=(1,-1,-1)$.
  Adding their equations gives $2R+U+V=0$, so the agent predicts a tie between the two tables at right without another call.}
  \label{fig:ard-pipeline}
\end{figure*}

The agent runs its drafts locally. In each query, the service
sums the table totals on each side and reports whether the
two sums match. The agent first looks for two tables that
every draft predicts will tie. If the service reports unequal
totals, their difference gives the agent a reference for
measuring other edits. For rules that sum row contributions,
the resulting ratios let the agent compare new tables.

\subsection{Testing a Prediction Shared by All Candidates}
\label{sec:ard-swaps}

Fix a nonempty finite set $\mathcal H$ of SQL drafts and
two categorical fields with finite ordered domains. For trips,
we vary pickup $i$ and destination $j$ within a group and
hold the other fields fixed. Each legal table has one real
total under the service's aggregation rule.

\paragraph{Swap destinations.}
Index the reference value of each field by zero. For $i,j>0$, form
\begin{equation}
 P_{ij}=\{(i,j),(0,0)\},\qquad Q_{ij}=\{(i,0),(0,j)\}.
 \label{eq:ard-swap}
\end{equation}
This $2\times2$ swap preserves each field's value counts~\citep{rapallo2010markov}.
We check both tables against schema constraints, foreign keys
and business rules, much as web simulators validate database edits~\citep{zhang2026worlds}.
Let $S$ index all legal swaps with $h(P_{ij})=h(Q_{ij})$ for
every $h\in\mathcal H$. Drafts can disagree on the amount.
If $S$ is empty, the agent stops without a call.

\paragraph{Interpret an unequal answer.}
Let $F(D)$ denote the hidden total on a multiset $D$ of records.
An unequal reply on a retained swap refutes every draft
under any aggregation rule. The agent keeps this pair to
reject later drafts that predict a tie on it. Under row additivity,
$F(D)=\sum_{(i,j)\in D}f_{ij}$, where $f_{ij}$ is the contribution
of one record. The swap then isolates the interaction
\begin{equation}
 R_{ij}=F(P_{ij})-F(Q_{ij})=f_{ij}+f_{00}-f_{i0}-f_{0j}.
 \label{eq:ard-interaction}
\end{equation}
Every separable fee $f_{ij}=u_i+v_j$ gives $R_{ij}=0$.
One unequal answer therefore rules out the entire separable family.

\paragraph{Change one field.}
Suppose all drafts charge separately for pickup and destination.
Let $i,j\in\{0,1\}$ mark airport endpoints. Consider two fees.
The first charges once for any trip involving an airport,
giving $i+j-ij$. The second charges only for trips between
airports, giving $ij$. On
$(P_{11},Q_{11})$ they give $(1,2)$ and $(1,0)$, respectively.
The fees sum to the separable rule $i+j$, so their swap
effects have equal magnitudes and opposite signs. Both rules
give the same equality bit for every combination of swaps.

Changing $(0,0)$ to $(1,0)$ raises the first fee by one and leaves
the second at zero. In general, the two single-field effects
and the interaction satisfy
\begin{equation}
 \begin{gathered}
 U_i=f_{i0}-f_{00},\qquad V_j=f_{0j}-f_{00},\\
 f_{ij}-f_{00}=U_i+V_j+R_{ij}.
 \end{gathered}
 \label{eq:ard-decompose}
\end{equation}
We compare the signs and magnitudes of these hidden effects
by testing which combinations cancel. Figure~\ref{fig:ard-pipeline}
shows the seven queries for $i+j-ij$.

\subsection{Comparing Edits on a Common Scale}
\label{sec:ard-recovery}

A \emph{contrast} is an ordered pair of legal tables. The agent
lists the $s=|S|$ swaps in lexicographic order, followed by
pickup edits $(i,0)$ for the distinct rows of $S$ and
destination edits $(0,j)$ for its distinct columns. It orders
each block of edits by index. Each edit compares the indicated
singleton with the reference singleton $(0,0)$. The agent
omits edits with an illegal singleton and fixes the resulting
$d$ contrasts before the first call.

Let $x_k$ be the first hidden total minus the second for contrast
$k$. Under row additivity, $x=(R,U,V)\in\mathbb R^d$ lists the swap,
pickup and destination effects in that order. For each $k$, a query
uses $|c_k|$ copies of the pair, reversing its sides for $c_k<0$.
The service sums the individual table totals on each side.
With an integer limit of $B\ge1$ copies per call, it returns
\begin{equation}
 \begin{gathered}
 y(c)=\mathbf 1\{c^\top x=0\},\\
 c\in\mathbb Z^d,\qquad 0<\|c\|_1\le B .
 \end{gathered}
 \label{eq:ard-oracle}
\end{equation}
A call costs $\|c\|_1$ copies. For the $k$th unit vector $e_k$,
the bit $y(e_k)$ tests $x_k=0$. For $k\ne\ell$ and $B\ge3$,
$e_k-2e_\ell$ costs three copies and tests $x_k=2x_\ell$.

\paragraph{What the bits identify.}
Multiplying every effect by the same nonzero constant
leaves the answers unchanged. We therefore seek signed
ratios. For recovery, we assume a known integer $A\ge1$ with
\begin{equation}
 \begin{gathered}
 x=\lambda z,\qquad \lambda\in\mathbb R\setminus\{0\},\\
 z\in\mathbb Z^d,\qquad \|z\|_\infty\le A .
 \end{gathered}
 \label{eq:ard-height}
\end{equation}
For example, $\lambda$ can be one cent and $A$ a bound from the fee
schedule and trip limit. For a nonzero integer vector,
$\operatorname{prim}$ divides out the greatest common divisor and
chooses the sign making the first nonzero entry positive.
Set $\operatorname{prim}(0)=0$. The \emph{direction} of $x$ is
$\operatorname{prim}(z)$, independent of the representation since
all such $z$ are proportional. Its \emph{height} is the largest
absolute entry of this primitive vector.

\subsection{Choosing Queries from the Recovered Prefix}
\label{sec:ard-prefix}

We call our strategy \emph{prefix sharing}. Ratios already known
constrain the common integer multiplier of earlier effects
and shorten the next search. This requires $B\ge B_*=\max\{2,2A-1\}$.
Below this threshold we test each swap once, report the
counterexamples and stop without estimating ratios.

\paragraph{Start with swaps.}
Initialize $r$ to the empty tuple. Test successive swaps with
$y(e_k)$, appending zero for each equality. If all $s$ swaps tie,
return $\bot$, meaning that no retained swap refutes the candidates.
At the first inequality append one. From then on, extend $r$ through
the remaining swaps and the single-field edits in order.

\paragraph{Bound the next denominator.}
Before coordinate $k$, the nonzero prefix $r\in\mathbb Z^{k-1}$
is the primitive direction of the first $k-1$ effects. Thus
$z_{<k}=g r$ for an unknown nonzero integer $g$. Set
$M=\|r\|_\infty$ and choose the smallest index $\ell$ with
$|r_\ell|=M$. In lowest terms the next ratio satisfies
\begin{equation}
 \frac{z_k}{g}=\frac{p}{q},\qquad
 |p|\le A,\qquad 1\le q\le\lfloor A/M\rfloor .
 \label{eq:ard-ratio}
\end{equation}
This follows from $q\mid |g|$ and $|g|M\le A$.

\paragraph{Test and extend.}
For $q=1,\ldots,\lfloor A/M\rfloor$, scan $p$ in the order
$0,1,-1,\ldots,A,-A$, skipping $\gcd(|p|,q)>1$.
The first equality determines the update.
\begin{equation}
 \begin{gathered}
 c=\operatorname{prim}(q r_\ell e_k-p e_\ell),\\
 y(c)=1\ \Longrightarrow\ r\gets(qr,p).
 \end{gathered}
 \label{eq:ard-update}
\end{equation}
Before reduction the tested difference is $\lambda r_\ell(qz_k-pg)$.
Thus equality identifies $z_k/g$. The new multiplier is $g/q$, and
coprimality keeps the prefix primitive. The new maximum is
$\max\{qM,|p|\}$. The denominator bound never increases and drops
by at least half when $q>1$.

Both $qM$ and $|p|$ are at most $A$. If both equal $A$, reduction
leaves two unit coefficients. Otherwise their sum is at most $2A-1$.
Every trial fits $B_*$. The first trial $(p,q)=(0,1)$ reduces to
$e_k$, so each swap gets its unit test. The agent requires
equality even for the last candidate. Exact replies guarantee
a match under \eqref{eq:ard-height}. If all tests fail, the agent
reports recovery failure and keeps the counterexamples.

For example, take $A=4$ and $r=(1)$. If $3x_2=2x_1$, the trial
$p/q=2/3$ extends $r$ to $(3,2)$. The new multiplier
$g'=g/3$ satisfies $3|g'|\le4$, forcing $|g'|=1$. All later trials use $q=1$.
Ratios to $x_1$ can still be fractional.

\paragraph{One pass over the contrasts.}
Algorithm~\ref{alg:ard} stores $O(d)$ entries. Its parameter $s$
controls whether the agent stops when every swap ties. Discovery sets $s=|S|>0$ and
saves each swap with $y(e_k)=0$.
Standalone recovery sets $s=0$ to disable early stopping. On
$x=(0,1,0)$ with one swap, discovery returns $\bot$ after one
call. Standalone recovery returns $(0,1,0)$ after three.

\begin{algorithm}[!t]
\caption{Prefix recovery with a swap check}
\label{alg:ard}
\begin{algorithmic}[1]
\Require $d,A,s$, exact $y$ with $B\ge B_*$
\State $r\gets()$
\For{$k=1,\ldots,d$}
  \If{$r$ has no nonzero entry}
    \State $r\gets(r,1-y(e_k))$
    \If{$k=s$ \textbf{and} $r=0$}
      \State \Return $\bot$
    \EndIf
    \State \textbf{continue}
  \EndIf
  \State $M\gets\|r\|_\infty$
  \State $\ell\gets\min\{t: |r_t|=M\}$
  \For{$q=1,\ldots,\lfloor A/M\rfloor$}
    \For{each admissible $p$ in trial order}
      \If{$y(\operatorname{prim}(q r_\ell e_k-p e_\ell))=1$}
        \State $r\gets(qr,p)$
        \State \textbf{break} both inner loops
      \EndIf
    \EndFor
  \EndFor
  \If{$r$ still has length $k-1$}
    \State \Return recovery failure
  \EndIf
\EndFor
\State \Return $r$
\end{algorithmic}
\end{algorithm}

\paragraph{Predict on new tables.}
After recovery, $x=\lambda g r$. Thus $c^\top r=0$ tests
cancellation even for $\|c\|_1>B$. Under row additivity, split
$r=(\widehat R,\widehat U,\widehat V)$ and set
$\widehat U_0=\widehat V_0=\widehat R_{i0}=\widehat R_{0j}=0$.
We cover the reference and each listed single-field edit.
An interior cell $(i,j)$ is covered exactly when its swap
and both edits are present. By \eqref{eq:ard-decompose},
\begin{equation}
 \begin{aligned}
 \widehat f_{ij}&=\widehat U_i+\widehat V_j+\widehat R_{ij}\\
               &=(f_{ij}-f_{00})/(\lambda g).
 \end{aligned}
 \label{eq:ard-output}
\end{equation}
For equal-sized tables of covered cells in one group, the
reference terms cancel. Score sums then agree exactly when
the totals agree. The agent abstains on all other pairs.
Knowing $f_{00}$ and one signed nonzero contrast suffices to
calibrate the scores.

For $i+j-ij$, the effects $(-1,1,1)$ give direction $(1,-1,-1)$.
Every trip touching an airport scores $-1$. Two $(1,1)$ trips
therefore tie with one $(1,0)$ trip and one $(0,1)$ trip. This
comparison tests $2R_{11}+U_1+V_1=0$. A direct query needs
four copies. With $B=2$, the agent predicts the answer
locally after the seven calls in Appendix~\ref{app:ard-example}.
The fee $ij$ predicts unequal totals.

\newcommand{\BlindTable}{%
\begin{table*}[!t]
\centering
\small
\setlength{\tabcolsep}{4.5pt}
\renewcommand{\arraystretch}{1.24}
\begin{tabular}{W{l}{112.8pt}*{6}{W{r}{55pt}}}
\toprule
& \multicolumn{3}{c}{\textbf{FDABench2} \quad $n_{\mathrm{mix}}=355$}
& \multicolumn{3}{c}{\textbf{BIRD-Interact Lite} \quad $n_{\mathrm{mix}}=450$} \\
\cmidrule(lr){2-4}\cmidrule(lr){5-7}
Method & Label acc.\upscore & Mixed pass\upscore & Numeric\upscore
       & Label acc.\upscore & Mixed pass\upscore & Numeric\upscore \\
\midrule
Direct column          & \textbf{83.47} & 8.17 & 6.25 & \textbf{81.36} & 6.22 & 4.20 \\
Cubes                  & 51.83 & 21.13 & 23.50 & 46.72 & 17.33 & 18.60 \\
AskWise                & \underline{74.26} & 20.00 & 21.75 & \underline{70.53} & 16.44 & 17.40 \\
PlanPool               & 68.91 & 21.41 & 24.25 & 63.87 & 17.56 & 19.20 \\
Cubes + resampling     & 65.38 & \underline{32.11} & \underline{33.25} & 59.61 & \underline{26.89} & \underline{27.60} \\
\ourrow \textbf{Ours}  & 48.72 & \textbf{44.23} & \textbf{39.25} & 43.19 & \textbf{38.67} & \textbf{34.60} \\
\bottomrule
\end{tabular}
\caption{Blind evaluation with the 7B backbone (\%). Label accuracy measures the share of correct predictions over 96 pairs
per trial (400 trials on FDABench2 and 500 on BIRD-Interact Lite). Mixed pass measures full-suite accuracy on the $n_{\mathrm{mix}}$ trials
with both ties and inequalities. It requires all 96 answers to be correct. Numeric is the share of all trials with every total correct after calibration.
Each column marks the \textbf{best} and \underline{second-best} values.}
\label{tab:blind-diagnostics}
\end{table*}
}

\newcommand{\SearchTable}{%
\begin{table*}[!t]
\centering
\small
\setlength{\tabcolsep}{2.6pt}
\renewcommand{\arraystretch}{1.15}
\begin{tabular}{W{l}{80.6pt}*{2}{W{r}{32pt}W{r}{30pt}W{r}{35pt}W{r}{43pt}W{r}{44pt}}}
\toprule
& \multicolumn{5}{c}{\textbf{FDABench2} \quad $n=318$}
& \multicolumn{5}{c}{\textbf{BIRD-Interact Lite} \quad $n=377$} \\
\cmidrule(lr){2-6}\cmidrule(lr){7-11}
Policy & Pass\upscore & Calls\downcost & Copies\downcost & Time\downcost & RAM\downcost
       & Pass\upscore & Calls\downcost & Copies\downcost & Time\downcost & RAM\downcost \\
\midrule
GBS                   & \textbf{64.47} & 13.82 & 23.71 & 286.43 & 118.72 & \underline{61.80} & 14.56 & 25.39 & 347.86 & 137.49 \\
EC$^2$                & \underline{64.15} & 13.74 & \underline{23.38} & 301.57 & 120.36 & \textbf{62.33} & 14.41 & \underline{24.86} & 365.21 & 139.83 \\
Fixed reference       & 53.46 & \underline{12.67} & 24.13 & \textbf{0.19} & \textbf{16.84} & 52.25 & \underline{13.28} & 25.52 & \textbf{0.21} & \textbf{16.91} \\
\ourrow \textbf{Ours} & 55.66 & \textbf{12.04} & \textbf{22.96} & \underline{0.24} & \underline{16.93} & 53.85 & \textbf{12.79} & \textbf{24.31} & \underline{0.27} & \underline{17.06} \\
\bottomrule
\end{tabular}
\caption{Fixed-grid search with the 7B backbone. All policies use the same $n$ trials per dataset ($d\le8$).
Pass (\%) requires all 96 predictions to be correct. Calls, copies, local search time (ms) and peak resident memory (MiB)
are averaged over all trials, including failures. Bold and underlined values rank first and second in each column.}
\label{tab:fixed-search}
\end{table*}
}

\begin{table*}[!t]
\centering
\small
\renewcommand{\arraystretch}{1}
\setlength{\tabcolsep}{2.06pt}
\begin{tabular}{W{l}{136pt}W{l}{46.5pt}*{2}{W{r}{24.8pt}W{r}{24.7pt}W{r}{34.5pt}W{r}{23.2pt}W{r}{29.7pt}}}
\toprule
& & \multicolumn{5}{c}{\textbf{FDABench2 Semantic Tests}}
& \multicolumn{5}{c}{\textbf{BIRD-Interact Lite (BI)}}\\
\cmidrule(lr){3-7}\cmidrule(lr){8-12}
Method & Output & Fixed\upscore & Blind\upscore & On miss\upscore & Calls\downcost & Copies\downcost
       & Fixed\upscore & Blind\upscore & On miss\upscore & Calls\downcost & Copies\downcost \\
\midrule
\grouprow\multicolumn{12}{l}{\textbf{Qwen2.5-Coder-7B-Instruct}}\\
Direct column & Column sum & 10.25 & 8.50 & 3.21 & \textbf{0.00} & \textbf{0.00} & 8.60 & 6.40 & 2.67 & \textbf{0.00} & \textbf{0.00} \\
Cubes~\citep{brancas2024cubes} & Initial draft & 27.75 & 26.25 & 0.00 & 13.47 & 29.16 & 22.60 & 21.40 & 0.00 & 14.12 & 31.08 \\
AskWise~\citep{liang2026askwise} & Initial draft & 26.50 & 24.75 & 0.00 & \underline{2.13} & \underline{3.24} & 21.80 & 20.20 & 0.00 & \underline{2.36} & \underline{3.71} \\
PlanPool~\citep{li2026planpool} & Initial draft & 28.00 & 26.75 & 0.00 & 5.74 & 10.82 & 23.20 & 21.80 & 0.00 & 6.37 & 12.43 \\
Cubes + resampling~\citep{han2026r3} & Final draft & \underline{39.25} & \underline{37.00} & \underline{15.36} & 16.34 & 36.79 & \underline{34.20} & \underline{30.80} & \underline{12.57} & 17.16 & 39.04 \\
\ourrow \textbf{Ours} & Cell scores & \textbf{49.50} & \textbf{39.75} & \textbf{56.43} & 9.83 & 18.67 & \textbf{46.20} & \textbf{35.20} & \textbf{46.79} & 10.72 & 20.81 \\
\grouprow\multicolumn{12}{l}{\textbf{Qwen2.5-Coder-14B-Instruct}}\\
Direct column & Column sum & 11.25 & 9.75 & 3.38 & \textbf{0.00} & \textbf{0.00} & 9.40 & 7.60 & 2.82 & \textbf{0.00} & \textbf{0.00} \\
Cubes~\citep{brancas2024cubes} & Initial draft & 30.25 & 28.75 & 0.00 & 13.28 & 28.53 & 25.00 & 23.60 & 0.00 & 13.89 & 30.17 \\
AskWise~\citep{liang2026askwise} & Initial draft & 29.50 & 27.25 & 0.00 & \underline{2.04} & \underline{3.16} & 24.20 & 22.80 & 0.00 & \underline{2.21} & \underline{3.46} \\
PlanPool~\citep{li2026planpool} & Initial draft & 31.25 & 29.50 & 0.00 & 5.29 & 9.87 & 25.80 & 24.60 & 0.00 & 6.14 & 11.89 \\
Cubes + resampling~\citep{han2026r3} & Final draft & \underline{42.75} & \underline{40.25} & \underline{16.17} & 15.93 & 35.62 & \underline{36.80} & \underline{34.40} & \underline{14.08} & 16.88 & 38.21 \\
\ourrow \textbf{Ours} & Cell scores & \textbf{48.75} & \textbf{42.00} & \textbf{62.78} & 10.31 & 19.73 & \textbf{45.80} & \textbf{38.60} & \textbf{54.08} & 11.27 & 21.97 \\
\grouprow\multicolumn{12}{l}{\textbf{Qwen3-Coder-30B-A3B-Instruct}}\\
Direct column & Column sum & 12.50 & 10.75 & 3.57 & \textbf{0.00} & \textbf{0.00} & 10.80 & 9.00 & 3.25 & \textbf{0.00} & \textbf{0.00} \\
Cubes~\citep{brancas2024cubes} & Initial draft & 33.75 & 32.00 & 0.00 & 12.78 & 27.46 & 27.60 & 26.40 & 0.00 & 13.51 & 29.28 \\
AskWise~\citep{liang2026askwise} & Initial draft & 32.50 & 30.75 & 0.00 & \underline{1.92} & \underline{2.98} & 26.60 & 25.20 & 0.00 & \underline{2.15} & \underline{3.32} \\
PlanPool~\citep{li2026planpool} & Initial draft & 34.25 & 32.75 & 0.00 & 4.96 & 9.28 & 28.40 & 27.00 & 0.00 & 5.62 & 10.63 \\
Cubes + resampling~\citep{han2026r3} & Final draft & \underline{45.00} & \underline{43.50} & \underline{17.46} & 15.46 & 34.57 & \underline{39.40} & \underline{37.20} & \underline{14.79} & 16.31 & 36.92 \\
\ourrow \textbf{Ours} & Cell scores & \textbf{47.75} & \textbf{44.25} & \textbf{69.84} & 10.64 & 20.42 & \textbf{45.00} & \textbf{41.20} & \textbf{60.65} & 11.73 & 22.68 \\
\bottomrule
\end{tabular}
\caption{Fixed-grid and blind pass rates (\%). \emph{On miss} covers blind trials in which all five drafts fail the suite.
Mean blind costs include failures. Within each backbone, \textbf{bold} and \underline{underlining} mark the best and second-best values.}
\label{tab:transfer}
\end{table*}

\newcommand{\ResultsAnalysis}{%
\begin{figure}[!t]
\centering
\includegraphics[width=\columnwidth]{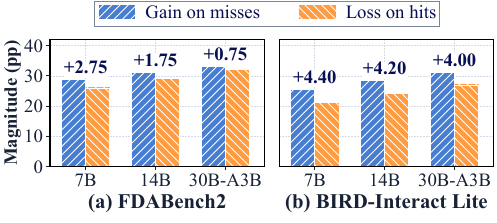}
\caption{Gains and losses per 100 blind trials relative to
resampling (Table~\ref{tab:pools}(c)). Labels show net gains.}
\label{fig:pool}
\end{figure}
\subsection{RQ1. Gains Depend on Draft Coverage}
\label{sec:transfer}
Our agent leads across all six benchmark and backbone
combinations (Table~\ref{tab:transfer}). It outperforms Cubes with
resampling by 2.75 to 12.00 percentage points on fixed
grids and 0.75 to 4.40 points in blind trials. It also uses fewer
calls and copies on average across all blind trials, including failures.

\BlindTable
\noindent\textbf{When does a draft help?}
Only the evaluator sees whether any draft passes the
hidden suite (a \emph{hit}) or all five fail (a \emph{miss}). On a hit,
Cubes can select a passing draft. Our agent starts recovery
only if a swap refutes all five drafts, including any that
pass the 96 hidden tests.

A swap can expose an error even in a passing draft because
the hidden suite covers only a finite set of table pairs.
On misses, our agent leads by 34.22 to 52.38 points.
Resampling leads on hits (Table~\ref{tab:pools}(c)).
In retrieval, the gain from a fixed workflow can likewise
change sign as the available evidence changes~\citep{ye2026workflows}.

\noindent\textbf{Why the overall gains are smaller.}
On FDABench2 at 30B-A3B, our agent and resampling pass
176 and 44 of 252 misses, respectively. On the 148 hits,
the counts are 1 and 130. The gain of 132 on misses nearly
cancels the loss of 129 on hits, leaving three extra passes
in 400 trials (Figure~\ref{fig:pool}).

On BIRD-Interact at the same model size, our agent gains
155 passes on 338 misses and loses 135 on 162 hits. The
net gain is 20 passes in 500 trials. Although our advantage
on misses is smaller here, misses are more frequent
(67.6\% versus 63.0\%) and resampling leads by less on hits
(83.3 versus 87.2 points).

\subsection{RQ2. Pair and Suite Rankings Diverge}
\label{sec:pair-accuracy}
\begin{figure}[!b]
\centering
\includegraphics[width=\columnwidth]{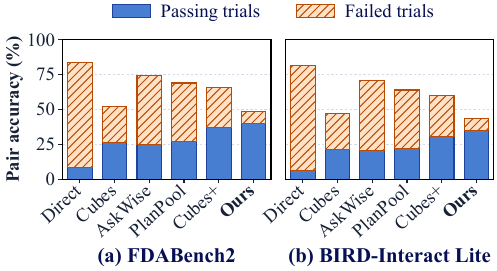}
\caption{Pair accuracy at 7B. Solid and hatched segments show correct labels from passing and failing blind trials. Cubes+ adds resampling (Table~\ref{tab:blind-diagnostics}).}
\label{fig:pair-accuracy}
\end{figure}
On both blind benchmarks at 7B, Direct column ranks first
on pairs and last on suites. Our agent ranks last on pairs
and first on suites (Figure~\ref{fig:pair-accuracy}). Passing suites account for
81.6\% of our correct labels on FDABench2 ($39.75/48.72$),
compared with 10.2\% for Direct column.

\begin{table}[!b]
\centering
\small
\setlength{\tabcolsep}{2.2pt}
\renewcommand{\arraystretch}{1.02}
\begin{tabular}{W{l}{52pt}W{c}{23pt}W{c}{23pt}*{2}{W{r}{27.3pt}W{r}{28pt}}}
\toprule
& \multicolumn{2}{c}{Components} & \multicolumn{2}{c}{FDABench2} & \multicolumn{2}{c}{BIRD-Interact} \\
\cmidrule(lr){2-3}\cmidrule(lr){4-5}\cmidrule(lr){6-7}
Variant & Edits & Share & Pass\,\upscore & $\Delta$ & Pass\,\upscore & $\Delta$ \\
\midrule
Cell-wise & \multicolumn{2}{c}{\emph{Cell tests}} & 23.75 & $-25.75$ & 19.60 & $-26.60$ \\
Swap only & \nomark & \yesmark & 13.25 & $-36.25$ & 10.80 & $-35.40$ \\
Fixed ref. & \yesmark & \nomark & 47.25 & $-2.25$ & 44.60 & $-1.60$ \\
\ourrow \textbf{Ours} & \yesmark & \yesmark & 49.50 & \textemdash & 46.20 & \textemdash \\
\bottomrule
\end{tabular}
\caption{7B fixed-grid pass rates (\%). $\Delta$ is the change
in percentage points from the full method to each variant.}
\label{tab:ablation}
\end{table}
\begin{table*}[!t]
\centering
\small
\setlength{\tabcolsep}{3.5pt}
\renewcommand{\arraystretch}{0.96}
\begin{tabular}{W{l}{78.8pt}*{12}{W{r}{28pt}}}
\toprule
& \multicolumn{6}{c}{\textbf{24 calls and 48 copies}} & \multicolumn{6}{c}{\textbf{No cumulative limits}} \\
\cmidrule(lr){2-7}\cmidrule(lr){8-13}
& \multicolumn{3}{c}{Magnitudes $\{1\}$} & \multicolumn{3}{c}{Magnitudes $\{1,2\}$}
& \multicolumn{3}{c}{Magnitudes $\{1\}$} & \multicolumn{3}{c}{Magnitudes $\{1,2\}$}\\
\cmidrule(lr){2-4}\cmidrule(lr){5-7}\cmidrule(lr){8-10}\cmidrule(lr){11-13}
Variant & $2{\times}2$ & $3{\times}3$ & $4{\times}4$ & $2{\times}2$ & $3{\times}3$ & $4{\times}4$ & $2{\times}2$ & $3{\times}3$ & $4{\times}4$ & $2{\times}2$ & $3{\times}3$ & $4{\times}4$ \\
\midrule
Cell-wise & 42 & 3 & 0 & 14 & 1 & 0 & 42 & 3 & 0 & 14 & 1 & 0 \\
Swap only & 20 & 1 & 0 & 0 & 0 & 0 & 20 & 1 & 0 & 0 & 0 & 0 \\
Fixed reference & 100 & 100 & 11 & 100 & 55 & 0 & 100 & 100 & 100 & 100 & 100 & 100 \\
\ourrow \textbf{Ours} & 100 & 100 & 11 & 100 & 60 & 0 & 100 & 100 & 100 & 100 & 100 & 100 \\
\bottomrule
\end{tabular}
\caption{Pass rates on controlled grids (\%) for 100 draws per grid and magnitude set.
Each rule has a nonzero interaction that all five drafts miss. Both regimes use the same draws and allow three copies per call.}
\label{tab:controlled}
\end{table*}
\begin{figure*}[!t]
\centering
\includegraphics[width=\textwidth]{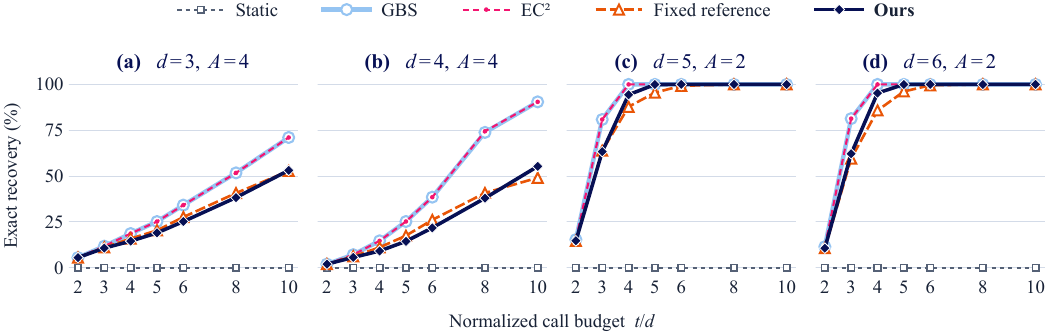}
\caption{Exact recovery under joint limits of $t$ calls and $2t$ copies. Each marker gives the share of targets recovered
at one budget. GBS and EC$^2$ coincide except at $t/d=8$ in (b). Static exceeds at least one limit at every plotted budget.}
\label{fig:budget}
\end{figure*}
\noindent\textbf{Where the errors occur.}
One error invalidates a suite. At equal pair accuracy,
an agent passes more suites if its errors cluster in fewer
trials. Direct column answers 83.47\% of pairs correctly on
FDABench2 and 81.36\% on BIRD-Interact, yet passes only
8.50\% and 6.40\% of suites, respectively.

\noindent\textbf{Tests with both answers.}
A constant prediction fails any suite that contains both
ties and inequalities. On these mixed suites, our agent passes 44.23\%
on \mbox{FDABench2} and 38.67\% on BIRD-Interact, compared
with 32.11\% and 26.89\% for resampling (Table~\ref{tab:blind-diagnostics}).
This gives 43 extra passes in 355 FDABench2 trials and 53
in 450 BIRD-Interact trials.

\noindent\textbf{Recovering totals.}
Equality leaves a common offset and scale undetermined.
After the agent commits to its answers, we reveal the
reference value and, for nonconstant rules, one signed
nonzero contrast (Appendix~\ref{app:setup-scoring}).
The agent must now recover both totals on all 96 pairs.
It does so in 39.25\% and 34.60\% of all trials,
respectively.

\subsection{RQ3. Edits Recover What Swaps Cancel}
\label{sec:edits}
Just as cross-modal alignment depends on which relations the
data support~\citep{xiao2026obsalign}, rule recovery depends on which
effects the edits expose. Swaps preserve value counts, so
single-field effects cancel. Without single-field edits, 7B
fixed-grid pass rates fall by 36.25 points on FDABench2 and
35.40 on BIRD-Interact. With both edit types, fixing the
reference costs 2.25 and 1.60 points, respectively (Table~\ref{tab:ablation}).

\begin{figure}[!b]
\centering
\includegraphics[width=\columnwidth]{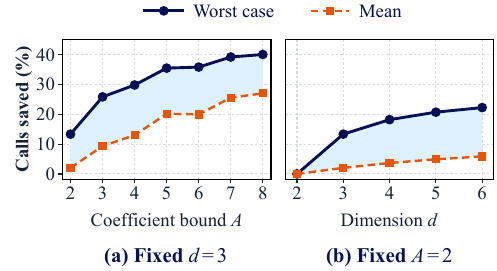}
\caption{Call savings over a fixed reference at $B=B_*$. The shaded band spans the relative reductions in mean and worst-case calls for runs to completion.}
\label{fig:call-savings}
\end{figure}
\noindent\textbf{Separating information from cost.}
For each grid size and magnitude set, we sample 100 rules
with interactions that all five drafts miss. We test each
rule with 24 calls and 48 copies, then lift both limits.
Both runs keep $B=3$.

\begin{figure*}[!t]
\centering
\includegraphics[width=\textwidth]{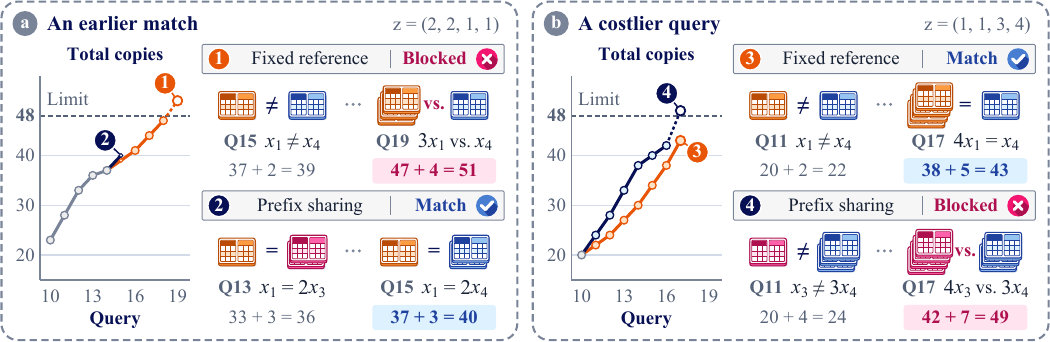}
\caption{Query traces at $d=A=4$, $B=7$ (Table~\ref{tab:recovery}). Each layer counts one copy. Gray marks shared queries. Open circles mark requests that exceed the 48-copy limit. In (b), Q17 costs five copies for the fixed reference and seven for sharing.}
\label{fig:query-traces}
\end{figure*}
On $3\times3$ grids with nonzero magnitudes 1 and 2, swaps alone
fail all 100 trials even without cumulative limits
(Table~\ref{tab:controlled}). With both edit types, the fixed reference
passes 55 trials and prefix sharing passes 60 under the caps.
Both pass all 100 with the caps lifted.

\SearchTable
On $4\times4$ grids with two
magnitudes, all four variants score zero under the caps.
Lifting the caps brings both ratio searches to 100\% while
the cell-wise and swap-only variants remain at zero.
The extra budget lets the ratio searches finish but cannot
restore the single-field effects that swaps cancel.

\subsection{RQ4. Copy Limits Can Reverse the Ranking}
\label{sec:recovery}
We test every direction, including zero, and continue even
when all swaps tie. Each query $c$ costs one call and
$\|c\|_1$ copies. A short sequence of queries with large
coefficients can thus cost more copies than a longer one.
We compare
the two ratio searches with a fixed list of queries (Static),
generalized binary search
(GBS)~\citep{nowak2011gbs} and equivalence class edge
cutting (EC$^2$)~\citep{golovin2010ec}.

Four of the 16 settings in Table~\ref{tab:sweep} have $d=2$.
Both ratio searches use the same number of calls and copies
in these settings. At most one ratio remains after the first
nonzero effect, so no later query can reuse it.
In all 12 settings with $d\geq3$, sharing cuts worst-case
calls proportionally more than mean calls. The reductions
are 40.0\% and 27.0\% at $d=3,A=8$
(Figure~\ref{fig:call-savings}a) and 22.2\% and 5.9\% at
$d=6,A=2$ (Figure~\ref{fig:call-savings}b).

\begin{table}[!t]
\centering
\small
\setlength{\tabcolsep}{2.2pt}
\renewcommand{\arraystretch}{1.05}
\begin{tabular}{W{l}{45pt}*{2}{W{r}{31.3pt}W{r}{22pt}}*{2}{W{r}{28.5pt}}}
\toprule
& \multicolumn{2}{c}{Calls\,\downcost} & \multicolumn{2}{c}{Copies\,\downcost} & \multicolumn{2}{c}{Solved (\%)\,\upscore} \\
\cmidrule(lr){2-3}\cmidrule(lr){4-5}\cmidrule(lr){6-7}
Policy & Mean & Max & Mean & Max & Calls & Both \\
\midrule
\grouprow \multicolumn{7}{l}{$d=6$, $A=2$, $B=3$\quad (7,449 directions)} \\
Static & 96.00 & 96 & 246.00 & 246 & 0.0 & 0.0 \\
GBS & 15.94 & 23 & 28.01 & 43 & 100.0 & 100.0 \\
EC$^2$ & 15.94 & 23 & 28.01 & 43 & 100.0 & 100.0 \\
Fixed ref. & 17.74 & 36 & 34.45 & 86 & 91.0 & 85.8 \\
\ourrow \textbf{Ours} & 16.69 & 28 & 33.41 & 62 & 99.2 & 95.3 \\
\grouprow \multicolumn{7}{l}{$d=4$, $A=4$, $B=7$\quad (2,929 directions)} \\
Static & 136.00 & 136 & 604.00 & 604 & 0.0 & 0.0 \\
GBS & 21.30 & 33 & 53.98 & 113 & 68.9 & 38.5 \\
EC$^2$ & 21.28 & 33 & 53.87 & 113 & 68.9 & 38.5 \\
Fixed ref. & 28.79 & 70 & 97.60 & 304 & 47.6 & 26.0 \\
\ourrow \textbf{Ours} & 22.81 & 42 & 77.35 & 172 & 58.1 & 21.7 \\
\bottomrule
\end{tabular}
\caption{Costs to completion and exact recovery rates
with 24 calls alone and with a further cap of 48 copies.}
\label{tab:recovery}
\end{table}
\noindent\textbf{Which limit binds?}
A policy can save calls and still run out of copies first. At $d=6,A=2$,
sharing outperforms the fixed reference by 9.5 points under
both limits (Table~\ref{tab:recovery}). At $d=A=4$, its 10.5-point lead
with 24 calls alone becomes a 4.3-point deficit when we cap
copies at 48.

Of the 1{,}701 directions that prefix sharing recovers
within 24 calls, 1{,}064 require more than 48 copies. The
fixed reference loses 630 of 1{,}393 directions to the same
cap. The 434 extra losses outweigh the initial lead of 308.
With 40 calls and 80 copies, prefix sharing again leads,
recovering 1{,}619 directions against 1{,}437 for the fixed
reference (Figure~\ref{fig:budget}b).

\noindent\textbf{Two paths through the same search.}
In Figure~\ref{fig:query-traces}a, both policies spend 36 copies
to establish $x_1=2x_3$ by Q13. The prefix is now $(2,2,1)$.
After ruling out $x_4=0$, prefix sharing tests $x_1=2x_4$
at Q15 and finishes with 40 copies. The fixed reference
first tests $x_4$ against integer multiples of $x_1$.
By the time it reaches Q19, it has spent 47 copies and
needs four more to test $x_4=3x_1$.

In Figure~\ref{fig:query-traces}b, the larger reference makes
the final test expensive. At Q17, prefix sharing needs
seven copies to test $4x_3=3x_4$ and has six left. The fixed
reference tests $4x_1=x_4$ for five copies and finishes with
43. The cost of confirming the last effect therefore depends
on the choice of reference.

\noindent\textbf{Search on benchmark grids.}
On 7B fixed-grid trials with $d\leq8$, GBS and EC$^2$ pass more suites
than prefix sharing. Both require more calls, more copies
and longer local searches (Table~\ref{tab:fixed-search}).
On FDABench2, GBS passes 64.47\% of suites and prefix
sharing passes 55.66\%. GBS spends 286.43\,ms on local
search per trial, including dictionary construction. Prefix
sharing spends 0.24\,ms. These times exclude model
generation and service latency.
}

\subsection{Query Complexity of Prefix Recovery}
\label{sec:ard-complexity}

\paragraph{Proof sketch.}
Under \eqref{eq:ard-height} with $B\ge B_*$, testing each ratio
against the first nonzero effect takes $\Theta(dA^2)$ calls in
the worst case. Prefix sharing reduces this to $\Theta(A^2+dA)$
with the same requirement to confirm every match
(Proposition~\ref{prop:ard-count}). At prefix height $M$, at most
$2A\lfloor A/M\rfloor$ noninteger ratios remain. Whenever the search
reaches them, the matching denominator $q\ge2$ at least doubles
the height. Summing the geometric series gives $O(A^2)$ noninteger
trials overall, plus at most $2A+1$ integer trials per effect.
For a nonempty set of retained swaps with all corresponding
single-field edits, suppose every multiset of covered cells
is legal. Then predicting all ties after a refutation determines
the direction. Theorem~\ref{thm:ard} uses this equivalence
to bound our worst-case calls by twice the adaptive optimum.

\section{Experiments}
\label{sec:experiments}

\noindent\textbf{RQ1.} When does rule discovery outperform resampling?\par
\noindent\textbf{RQ2.} Does pair accuracy predict success on a full suite?\par
\noindent\textbf{RQ3.} What do single-field edits add to swaps?\par
\noindent\textbf{RQ4.} When do fewer calls yield more exact recoveries?

\subsection{Experimental Setup}
\label{sec:setup}

\noindent\textbf{Benchmarks and metrics.}
We adapt FDABench2 Semantic Tests~\citep{wang2026fdabench}
and BIRD-Interact Lite~\citep{huo2026interact} to equality
queries. A trial passes if the agent answers all 96 comparisons
across three hidden batches correctly. An abstention counts
as a failure. We supply the contrasts in fixed-grid trials.
In blind trials the agent chooses the fields. Both settings
use the same hidden suites. Five seeds per rule give 400 and
500 trials per backbone, respectively.

\noindent\textbf{Comparison protocol.}
We give our agent and adaptations of Cubes~\citep{brancas2024cubes},
AskWise~\citep{liang2026askwise} and PlanPool~\citep{li2026planpool}
the same five SQL drafts and one-bit feedback. All agents
see the schema and a SQL template with the rule hidden.
They choose their edits before testing the drafts. In a variant
based on R$^3$-SQL~\citep{han2026r3}, Cubes resamples once
if the replies rule out all five drafts. Direct column sums
one field without feedback.

\noindent\textbf{Backbones and implementation.}
We run Qwen2.5-Coder (7B, 14B) \citep{hui2024coder} and
Qwen3-Coder (30B-A3B) \citep{qwen2025coder} Instruct models
on eight 80\,GB A100s. Each trial allows 24 calls and 48
copies in total ($A=2$, $B=3$). Appendix~\ref{app:setup} gives the full protocol.

\ResultsAnalysis
\section{Conclusion}
\label{sec:conclusion}

A single comparison can expose a mistake shared by every
draft. When the service rejects a predicted tie, our agent
uses the hidden difference to measure the relative effects
of swaps and single-field edits. In blind trials, rule discovery
leads when all five drafts fail the hidden suite, and resampling
leads when at least one passes. Reporting these groups
separately helps distinguish an agent's ability to discover
a rule from its ability to select a passing draft. How can an agent use early replies
to divide a fixed budget between resolving disagreements
and testing predictions the drafts share?

\bibliography{references,related_work_new}

\appendix
\section{From Legal Edits to a Prediction}
\label{app:ard-example}

\paragraph{What swaps preserve.}
Fix an $m\times n$ grid of valid field values, indexed from zero.
Let $C$ be the difference between the cell counts of two tables
with identical row and column totals. Write $E_{ij}$ for the matrix
with a single unit entry at $(i,j)$. Then
\begin{equation}
 C=\sum_{i=1}^{m-1}\sum_{j=1}^{n-1}
 C_{ij}\bigl(E_{ij}+E_{00}-E_{i0}-E_{0j}\bigr).
 \label{eq:ard-basis}
\end{equation}
Both sides agree off the reference row and column. Zero margins fix the
remaining entries. Under row additivity, every comparison preserving
both margins therefore depends only on the interactions. In particular, replacing
$f_{ij}$ by $\alpha f_{ij}+u_i+v_j$ with $\alpha\ne0$ preserves every
such equality bit. This ambiguity persists at every capacity $B$.

Given the joint direction of all $(m-1)(n-1)$ swaps and $m+n-2$
single-field edits, \eqref{eq:ard-decompose} determines the $mn-1$
relative contributions up to one common scale.

\paragraph{A complete trace.}
Table~\ref{tab:ard-trace} follows the airport fee $i+j-ij$ for
$A=1$, $B=2$ and $x=(R_{11},U_1,V_1)=(-1,1,1)$. The scores for
$(0,0),(1,0),(0,1),(1,1)$ are $0,-1,-1,-1$. The fee $ij$ gives
$(1,0,0)$ and disagrees on the second query.
Three unit tests and four two-copy ratio tests use eleven copies.
Calls four and seven give $R_{11}+U_1=0$ and $R_{11}+V_1=0$.
Adding them gives $2R_{11}+U_1+V_1=0$, the four-copy comparison
in Figure~\ref{fig:ard-pipeline} that exceeds the capacity of a
single call.

\begin{table}[b]
\centering
\begin{tabular*}{\columnwidth}{@{\extracolsep{\fill}}ccccc@{}}
\toprule
Call & Effect & Query $c$ & $y(c)$ & Prefix after call \\
\midrule
1 & $R_{11}$ & $(1,0,0)$  & $0$ & $(1)$ \\
2 & $U_1$    & $(0,1,0)$  & $0$ & $(1)$ \\
3 & $U_1$    & $(1,-1,0)$ & $0$ & $(1)$ \\
4 & $U_1$    & $(1,1,0)$  & $1$ & $(1,-1)$ \\
5 & $V_1$    & $(0,0,1)$  & $0$ & $(1,-1)$ \\
6 & $V_1$    & $(1,0,-1)$ & $0$ & $(1,-1)$ \\
7 & $V_1$    & $(1,0,1)$  & $1$ & $(1,-1,-1)$ \\
\bottomrule
\end{tabular*}
\caption{The airport example takes seven calls and eleven contrast
copies. A bit of $1$ confirms the tested equality.}
\label{tab:ard-trace}
\end{table}

\section{Query Complexity of Exact Prediction}
\label{app:ard-proof}

Fix the drafts and a nonempty set $S$ of retained swaps.
Include every single-field edit for its rows and columns. Assume every multiset of covered
cells is legal within the group. For any row-additive rule satisfying
\eqref{eq:ard-height}, the agent must return the following predictor
for every pair of equal-sized tables on the covered cells.
\begin{equation}\label{eq:ard-target}
 \mathcal P_F(D,D')=
 \begin{cases}
  \bot, & R=0,\\
  \mathbf 1\{F(D)=F(D')\}, & R\ne0 .
 \end{cases}
\end{equation}
Learners start without answers and make all predictions
locally after querying \eqref{eq:ard-oracle}. The capacity $B$
limits copies in each call. There is no cumulative budget. We minimize worst-case calls, including swap search,
over deterministic learners. Denote the optima with adaptive queries
and with a fixed list by $T_{\rm adaptive}$ and $T_{\rm nonadaptive}$.

A \emph{sequential} learner at step $k=1,\ldots,d$ may query any
legal form on the first $k$ entries. It must determine their
primitive direction, including zero, before leaving that step.
It stops at $s$ if all swaps tie. Write $T_{\rm seq}$ for its optimal
worst-case cost under \eqref{eq:ard-height}. With \emph{verification},
$x$ is an arbitrary fixed real vector. The same procedure must now
stop and report failure at the first prefix admitting no representation
of the form \eqref{eq:ard-height}.

Let $L_A$ count distinct ratios of integers $p/q$ with
$|p|\le A$ and $1\le q\le A$, including zero. Define
\begin{equation}\label{eq:ard-principal}
 D_{A,d}=\max\{L_A,\,2A(d-1)\}.
\end{equation}

\begin{theorem}[The cost of resolving effects in order]
\label{thm:ard}
When $R\ne0$, exact prediction determines the effect direction
and conversely. The task in \eqref{eq:ard-target} is solvable
exactly when $B\ge B_*$. At every such capacity,
Algorithm~\ref{alg:ard} minimizes worst-case calls among sequential
learners with verification. Its worst-case cost $W_{\rm prefix}$
is attained under \eqref{eq:ard-height}. The costs satisfy
\begin{equation}\label{eq:ard-rate}
 \begin{aligned}
 T_{\rm seq}&=L_A+2A(d-2),\\
 W_{\rm prefix}&=T_{\rm seq}+d-1,\\
 D_{A,d}&\le T_{\rm adaptive}\le T_{\rm seq}\\
 &\le W_{\rm prefix}\le 2T_{\rm adaptive}.
 \end{aligned}
\end{equation}
As $A\to\infty$, uniformly in $d$, $S$ and $B\ge B_*$,
\begin{equation}\label{eq:ard-leading}
 T_{\rm adaptive}=D_{A,d}+O(A^{3/2}).
\end{equation}
In this limit both sequential costs divided by $T_{\rm adaptive}$
tend to two if $2A(d-1)/L_A\to1$, and to one if either term in
\eqref{eq:ard-principal} is negligible relative to the other.
At $B=B_*$, fixed lists require
$T_{\rm nonadaptive}=\Theta(d^2A^2)$. The prediction results hold
for tables of at most $H_A=\max\{2,3A-2\}$ records each.
\end{theorem}

\paragraph{Proof outline.}
Once a swap refutes the drafts, ties on short tables determine
all effect ratios. A lower bound on learning the direction thus
applies even to a learner that outputs only predictions.
A sequential learner must finish each prefix before moving on.
An unrestricted learner can first group equal effects and use short
relations among distinct values to resolve several entries together.
Section~\ref{app:ard-conclusion} combines the resulting bounds to prove
Theorem~\ref{thm:ard}.

\subsection{What Can a New Table Reveal?}
\label{app:ard-ident}
Write $G=\{-A,\ldots,A\}$. Every $z\in G^d$ is compatible with
the same drafts and retained swaps. Set $f_{00}=0$, assign
the entries of $z$ to $(R,U,V)$ and use \eqref{eq:ard-decompose}
on the interior cells. The retained set depends only on the candidate
programs and legality. Adding a constant to each record and multiplying
all contributions by the same nonzero scalar preserve equal-size
comparisons. We can therefore work in integer units under
\eqref{eq:ard-height}.

\paragraph{Basic tests.}
A unit test checks whether an entry is zero. For $k\ne\ell$ and $z_\ell\ne0$,
testing $q e_k-p e_\ell$ for the reduced fractions $p/q$ in the list
of length $L_A$ identifies $z_k/z_\ell$. The list contains the true ratio
exactly once, and only that test gives equality. A reduced pair
has $q+|p|\le 2A-1$ unless $q=|p|=A$, which requires $A=1$.
Thus $B_*$ suffices. All ratios to one nonzero entry determine the
direction by clearing denominators and taking the primitive vector.

\begin{lemma}[Information in the swaps]\label{lem:ard-swaps}
At $B\ge B_*$ two rules agree on all swap-only queries exactly when
$f'_{ij}=\alpha f_{ij}+u_i+v_j$ on the covered cells, with
$\alpha\ne0$. At any capacity, removing even one listed single-field
edit precludes uniform prediction on the original covered cells,
even under the promise $R\ne0$.
\end{lemma}
\begin{proof}
The basic tests restricted to swaps give $R'=\alpha R$, with
$\alpha=1$ when both vanish. Put $b_{ij}=f'_{ij}-\alpha f_{ij}$.
The vanishing interactions give
\begin{equation}\label{eq:ard-offset}
 b_{ij}=b_{i0}+b_{0j}-b_{00}=u_i+v_j
\end{equation}
with $u_i=b_{i0}$ and $v_j=b_{0j}-b_{00}$, including the boundary.
Conversely these offsets cancel from every swap, so each swap
combination scales by $\alpha$ and preserves its bit.
If edit $\ell$ is missing, take $z=e_1$ and $z'=e_1+e_\ell$
with coordinate one a swap. Both refute the candidates. All
available queries have $c_\ell=0$ and give the same reply on
both inputs. The singleton for that edit ties with the reference
only under $z$.
\end{proof}

\begin{lemma}[Sharp table length]\label{lem:ard-horizon}
The equality bits on equal-sized tables of at most $H_A=\max\{2,3A-2\}$
records each determine the direction, including the zero direction.
This is the smallest such length. On the branch $R\ne0$ the same
minimum holds except when $A=s=1$, where one record per table suffices.
\end{lemma}
\begin{proof}
First recover the joint direction of all boundary effects $(U,V)$.
Each is a singleton difference. Realize a sum of these differences
by placing the corresponding records on opposite sides, reversing
negative terms. Each basic test uses at most $B_*\le H_A$ records
per side. If every boundary effect vanishes, all
$R_{ij}=f_{ij}-f_{00}$ are themselves singleton differences.
Apply the basic tests to that block, including the all-zero case.

Otherwise fix a nonzero boundary effect. For $U_i=V_j=0$,
compare the singleton difference $f_{ij}-f_{00}$ to this effect.
For $U_i\ne0$, test a possible ratio $R_{ij}/U_i=p/q$ by cancelling
common records before evaluating the predictor. The difference
and the record count per side become
\begin{equation}\label{eq:ard-short}
 \begin{aligned}
 qR_{ij}-pU_i
    &=q(f_{ij}-f_{0j})\\
    &\quad +(q+p)(f_{00}-f_{i0}),\\
 H(p,q)&=q+|q+p|.
 \end{aligned}
\end{equation}
When $U_i=0$ and $V_j\ne0$, the two differences are
$f_{ij}-f_{i0}$ and $f_{00}-f_{0j}$ with the same coefficients.
The following bounds account for every sign and denominator.
\begin{equation}\label{eq:ard-short-bounds}
 \begin{aligned}
 H(p,q)&=-p\le A &&(q+p<0),\\
 H(p,q)&=2q+p &&(q+p\ge0),\\
 2q+p&\le 2(A-1)+A &&(q<A)\\
 & =3A-2 .
 \end{aligned}
\end{equation}
For $q=A\ge2$, exceeding $3A-2$ forces $p\ge A-1$.
Coprimality excludes $p=A$. At $A=1$ only $(p,q)=(1,1)$
exceeds two. Thus one can infer the sole untested fraction by
elimination. The recovered boundary ratios put all the interactions
on one scale. Conversely a direction suffices at every size by
\eqref{eq:ard-output}, with a constant score for the zero direction.
On $R\ne0$ the learner can evaluate the returned predictor locally
on these comparisons without additional service calls.

\emph{Necessity for $A\ge2$.}
Give every boundary effect value $u$ and every interaction value
$\rho$. The three cell groups have relative scores $0,u,2u+\rho$.
Consider $(u,\rho)=(A,A-1)$ and $(A-1,A)$. Both rules have
$R\ne0$. Let $b$ and $t$ be the differences in nonreference
boundary counts and interior counts between two tables of size $h$.
In each rule $\gcd(u,2u+\rho)=1$. A tie with $t\ne0$ forces
\begin{equation}\label{eq:ard-record-lower}
 \begin{aligned}
 ub&=-(2u+\rho)t,\qquad u\mid t,\\
 h&\ge |b|=(2u+\rho)|t|/u\\
  &\ge 2u+\rho\ge 3A-2 .
 \end{aligned}
\end{equation}
Below this length ties require $b=t=0$ under both rules. At length
$3A-2$, compare $A-1$ interior records padded with $2A-1$ reference
records against $3A-2$ nonreference boundary records. Only the
second rule gives equality.

\emph{The ternary case.}
For $A=1$, the choices $(u,\rho)=(1,0),(1,1)$ have distinct
directions and agree on all singleton ties. To keep both rules
on $R\ne0$ when $s\ge2$, set the incident boundary effects of the
first swap to one and all other boundary effects to zero. Give the
second swap effect $-1$, leave later swaps at zero and vary the
first between zero and one. Its cell changes from two to three.
Every other score belongs to $\{-1,0,1\}$, so singleton ties agree.

Finally let $A=s=1$ and $R\ne0$. Singletons locate the zero boundary
entries and tell whether the nonzero entries have the same sign.
If both vanish the direction is fixed. Otherwise normalize the first
nonzero boundary effect to one. The boundary sum belongs to $\{0,1,2\}$.
The respective pairs of possible interior scores are
$\{-1,1\},\{0,2\},\{1,3\}$. Exactly one score in each pair matches a
known score in $\{0,1\}$. Singleton comparisons decide which occurs.
\end{proof}

Thus \eqref{eq:ard-target} assigns one label to all inputs with
$R=0$ and a distinct label to each direction with $R\ne0$.

\subsection{Which Ratios Remain Feasible?}
\label{app:ard-count}
For $1\le q,n\le A$ write
\begin{equation}\label{eq:ard-list}
 \begin{aligned}
 C_A(q)&=\#\{p\in\{1,\ldots,A\}:\gcd(p,q)=1\},\\
 S_A(n)&=\sum_{q=2}^{n}C_A(q),\\
 L_A&=2A+1+2S_A(A).
 \end{aligned}
\end{equation}
There are $2A+1$ integer trials. Each higher denominator
contributes two signs for every coprime positive numerator.

\begin{lemma}[Combining denominator ranges]\label{lem:ard-denoms}
For positive integers $m,n$ with $mn\le A$,
\begin{equation}\label{eq:ard-slack}
 S_A(mn)-S_A(m)-S_A(n)\ge(m-1)(n-1).
\end{equation}
\end{lemma}
\begin{proof}
For $2\le q\le n$ let $\ell$ be its smallest prime divisor and take
the unique $v\ge0$ with $\ell^v\le m<\ell^{v+1}$. Map
$q$ to $\psi(q)=q\ell^v$. The image has exactly the prime divisors
of $q$, including the same smallest one. Hence $\psi(q)$ and $m$
determine $\ell,v$ and then $q$. In particular,
\begin{equation}\label{eq:ard-injection}
 \begin{aligned}
 m&<\ell^{v+1}\le\psi(q)\le qm\le mn,\\
 C_A(\psi(q))&=C_A(q).
 \end{aligned}
\end{equation}
The injection occupies $n-1$ of the $m(n-1)$ positions in
$\{m+1,\ldots,mn\}$. Each unused position contributes at least
the numerator one. Summing gives \eqref{eq:ard-slack}, including
the empty range at $n=1$.
\end{proof}

\begin{lemma}[Extensions of a primitive prefix]\label{lem:ard-extend}
Suppose $x_{<k}=\gamma r$ with $\gamma\ne0$,
$r=\operatorname{prim}(r)\ne0$ and $M=\|r\|_\infty\le A$.
Put $J=\lfloor A/M\rfloor$.
The extended prefix satisfies \eqref{eq:ard-height} exactly when
$x_k/\gamma$ belongs to
\begin{equation}\label{eq:ard-candidates}
 \begin{aligned}
 \mathcal F_J&=\{p/q: p,q\in\mathbb Z,\ |p|\le A,\\
 &\qquad 1\le q\le J,\ \gcd(|p|,q)=1\}.
 \end{aligned}
\end{equation}
For $p/q\in\mathcal F_J$, every nonzero reference $r_\ell$
in \eqref{eq:ard-update} tests the same extension within capacity
$B_*$. A match gives direction $(qr,p)$.
\end{lemma}
\begin{proof}
If the new prefix has an integer representative of height at most
$A$, its first $k-1$ entries are $gr$ for some nonzero integer $g$.
An integer linear combination of entries of $r$ equals one,
so the same combination recovers the multiplier. Write $z_k$ for the
new entry. Reducing $z_k/g$ divides both magnitudes by their gcd,
giving $|p|\le A$ and $q\le |g|\le J$. Conversely, if
$x_k/\gamma=p/q$, then
\begin{equation}\label{eq:ard-multiplier}
 \begin{aligned}
 x_{\le k}&=(\gamma/q)(qr,p),\\
 \gcd(qr_1,\ldots,qr_{k-1},p)&=\gcd(q,p)=1,\\
 M'=\|(qr,p)\|_\infty&=\max\{qM,|p|\}\le A .
 \end{aligned}
\end{equation}
The first nonzero entry stays positive. Counting both signs
in \eqref{eq:ard-list} gives $|\mathcal F_J|=2A+1+2S_A(J)$.

Before reduction the form in \eqref{eq:ard-update} evaluates to
$r_\ell(qx_k-p\gamma)$. Dividing by the gcd and fixing the sign
preserve its zero set. The number of copies after reduction is
\begin{equation}\label{eq:ard-copies}
 b_\ell(p,q)=
 \frac{q|r_\ell|+|p|}{\gcd(q|r_\ell|,|p|)}\le B_* .
\end{equation}
Both magnitudes are at most $A$. When both equal $A$ the quotient
is two. In all other cases the numerator is at most $2A-1$.
\end{proof}

For a fixed trial order and stopping rule, all nonzero references
produce the same bits and hence the same updates by induction.
Even the first nonzero entry suffices throughout. Minimizing
\eqref{eq:ard-copies} at each trial therefore minimizes total
copies on every input among single-reference implementations
of these trials, with no change in call count.

\subsection{The Exact Cost of Resolving Each Prefix}
\label{app:ard-sequential}

\begin{proposition}[Remaining calls]\label{prop:ard-remaining}
Let $\delta=0$ when \eqref{eq:ard-height} is guaranteed and
$\delta=1$ for verification. At a sequential step boundary after
a nonzero swap, let the resolved direction have height $M$ and
let $t$ entries remain unvisited. For $B\ge B_*$ the optimal
worst-case remaining cost is
\begin{equation}\label{eq:ard-value}
 V_t^\delta(M)=
 \begin{cases}
  0,& t=0,\\
  (2A+\delta)t+2S_A(J),&t\ge1,
 \end{cases}
\end{equation}
where $J=\lfloor A/M\rfloor$. The same formula holds after a nonzero
prefix in standalone direction recovery.
\end{proposition}
\begin{proof}
Take $t\ge1$. All past queries concern the resolved prefix.
Multiplying the prefix by a common nonzero factor preserves these
answers. Consequently every extension in
Lemma~\ref{lem:ard-extend} is still possible, with unvisited entries
set to zero.

\emph{Lower bound.}
At step $k$, writing $u=x_k/\gamma$, any permitted query reduces to
\begin{equation}\label{eq:ard-one-root}
 c^\top x=0\quad\Longleftrightarrow\quad
 \langle c_{<k},r\rangle+c_k u=0 .
\end{equation}
For $c_k=0$, the prefix fixes the reply. For $c_k\ne0$, the equation
has one root. An adversary can answer unequal while at least
two candidates remain.
This forces $|\mathcal F_J|-1$ calls. For verification, the last candidate
must itself give equality on a test with $c_k\ne0$. Every finite
sequence of such misses admits real values outside $\mathcal F_J$ with
the same transcript. Accepting the last candidate without testing it
would accept those infeasible prefixes as well.

After this step, every resulting primitive prefix $r'$ has at least
the $2A+1$ extensions $(r',p)$ with $-A\le p\le A$. Repeat the same
strategy. Each extension rescales all old entries together, so the
last vector realizes the entire transcript. The cost is at least
\begin{equation}\label{eq:ard-seq-lower}
 \begin{aligned}
 &|\mathcal F_J|-1+\delta+(t-1)(2A+\delta)\\
 &\qquad=(2A+\delta)t+2S_A(J).
 \end{aligned}
\end{equation}

\emph{Upper bound.}
Use the order in Section~\ref{sec:ard-prefix}. For $\delta=0$ infer
the last candidate of the entire list once all others have failed.
For $\delta=1$ test it. A complete list of misses proves
infeasibility by Lemma~\ref{lem:ard-extend}. Every longer feasible
prefix would restrict to a feasible one at this step.

Let $C$ be the number of calls in the step. For a successful
extension put $J'=\lfloor A/M'\rfloor$. The step cost satisfies the
following bound in terms of the two denominator limits.
\begin{equation}\label{eq:ard-potential}
 \begin{aligned}
 qJ'&\le\lfloor A/M\rfloor=J,\\
 C&\le2A+\delta+2S_A(J)-2S_A(J').
 \end{aligned}
\end{equation}
The first line follows from $M'\ge qM$. For the second, consider
where the true denominator falls in the list.

If $q=J$, then $J'=1$ and the full list costs at most
$|\mathcal F_J|-1+\delta$ calls. This includes $J=1$.
For $q=1<J$, every integer except $-A$ costs at most $2A$ calls.
Reaching the last integer takes $2A+1$ calls and sets $M'=A$, so
$S_A(J)-S_A(J')\ge1$.

For $1<q<J$, reaching the end of the block for $q$ costs at most
$2A+1+2S_A(q)$ calls. If $J'=1$, then $S_A(J)-S_A(q)\ge1$.
For $J'\ge2$, Lemma~\ref{lem:ard-denoms} gives
\begin{equation}\label{eq:ard-drop}
 \begin{aligned}
 S_A(J)-S_A(q)-S_A(J')
 &\ge S_A(qJ')-S_A(q)\\
 &\quad -S_A(J')\\
 &\ge(q-1)(J'-1)\ge1 .
 \end{aligned}
\end{equation}
Thus in both cases $2S_A(q)+1\le2S_A(J)-2S_A(J')$.
On verification failure set the terminal $J'$ to one. The full
list again satisfies the cost bound in \eqref{eq:ard-potential}.

For $u\le t$ executed steps, denote the successive denominator
limits by $J_0=J,J_1,\ldots,J_u$. Summation yields
\begin{equation}\label{eq:ard-telescope}
 \begin{aligned}
 \sum_{i=1}^u C_i
 &\le (2A+\delta)u+2S_A(J_0)-2S_A(J_u)\\
 &\le (2A+\delta)t+2S_A(J).
 \end{aligned}
\end{equation}
This attains \eqref{eq:ard-seq-lower}. Each step
spends at most $2S_A(J)-2S_A(J')$ trials on nonintegers by the same
cases, hence at most $2S_A(J_0)$ in total.
\end{proof}

\begin{proposition}[Costs from the first swap]\label{prop:ard-count}
Under \eqref{eq:ard-height}, let $W_{\rm first}$ denote the worst-case
cost of testing each raw ratio to the first nonzero effect with a
fresh list of length $L_A$ in the order of Section~\ref{sec:ard-prefix},
confirming each match. For $B\ge B_*$,
\begin{equation}\label{eq:ard-counts}
 \begin{aligned}
 T_{\rm seq}&=L_A+2A(d-2),\\
 W_{\rm prefix}&=1+L_A+(d-2)(2A+1),\\
 W_{\rm first}&=1+(d-1)L_A .
 \end{aligned}
\end{equation}
Algorithm~\ref{alg:ard} attains the sequential verification optimum.
The costs also hold for standalone recovery with $d\ge2$.
\end{proposition}
\begin{proof}
A unit test distinguishes a zero first entry from a nonzero one.
Both are possible, so one call is necessary. For a first nonzero
effect at $i<d$ we obtain
\begin{equation}\label{eq:ard-start}
 \begin{aligned}
 i+V_{d-i}^\delta(1)
 &= i+(d-i)(2A+\delta)+2S_A(A)\\
 &\le 1+V_{d-1}^\delta(1).
 \end{aligned}
\end{equation}
All-zero prefixes through stopping cost at most $d$ calls, as does a
first nonzero entry at $d$. The adversary can choose a nonzero first
entry and apply Proposition~\ref{prop:ard-remaining}. Substitution
of \eqref{eq:ard-list} gives the first two costs. For the fresh-list
procedure, each subsequent entry takes at most $L_A$ calls.

\emph{Where equality holds.}
Put $a=\max\{1,A-1\}$. The last reduced fraction in trial order is
$-a/A$. Take
\begin{equation}\label{eq:ard-worst}
 \begin{aligned}
 z^{\rm prefix}&=(A,-a,-A,\ldots,-A),\\
 z^{\rm first}&=(A,-a,-a,\ldots,-a).
 \end{aligned}
\end{equation}
Both force the complete list at coordinate two. On the first input
the new multiplier is one and every later match is the last integer
$-A$. On the second every ratio to the first coordinate is $-a/A$.
Both inputs start with a nonzero swap, so the stopping rule
preserves these costs.
\end{proof}

Sharing the prefix saves $(d-2)(L_A-2A-1)$ calls in the worst
case, reducing $\Theta(dA^2)$ to $\Theta(A^2+dA)$ by
Lemma~\ref{lem:ard-coprime}. On individual inputs the ordering
can reverse. For $A=2$ and $z=(2,1,2)$ both procedures find $1/2$.
The prefix then tests $0,1,-1,2$ while a fresh list stops after $0,1$.

\paragraph{The cost of confirmation.}
With $A=1$ and $d=3$, the two sequential optima in
\eqref{eq:ard-counts} are five calls under the height promise and
seven with verification. In Figure~\ref{fig:ard-pipeline} the
difference comes from calls four and seven in Table~\ref{tab:ard-trace}.
Each confirms a ratio that the height promise alone would let
us infer by elimination. To see why verification needs these tests,
take $A=1$ and $x=(1,2,0)$.
The second entry fails the trials for zero and one, just as $-1$
would. The final trial distinguishes them.

\subsection{Lower Bounds Against Adaptive Queries}
\label{app:ard-lower}
Even with unlimited capacity, a single unknown ratio together
with the outcome $\bot$ forces $L_A$ calls. A second obstruction
comes from the full integer grid. On inputs with a nonzero first
swap, an adversary makes the product of the query forms that yield
inequality vanish off a single line. Interpolation then gives a
lower bound that grows with $d$.

\begin{lemma}[A grid coefficient]\label{lem:ard-grid}
Let $\Delta(t)=\prod_{a\in G\setminus\{t\}}(t-a)$ for $t\in G$.
If a polynomial $P\in\mathbb Q[X_1,\ldots,X_d]$ has total degree
below $2Ad$, then
\begin{equation}\label{eq:ard-grid}
 \sum_{z\in G^d}\frac{P(z)}{\prod_{j=1}^d\Delta(z_j)}=0 .
\end{equation}
In particular a polynomial nonzero at exactly one grid point has
degree at least $2Ad$.
\end{lemma}
\begin{proof}
For $0\le b<2A$, interpolate $X^b$ from the $2A+1$ distinct points
of $G$ and take the leading coefficient of degree $2A$. This gives
\begin{equation}\label{eq:ard-lagrange}
 \begin{aligned}
 X^b &=\sum_{t\in G}\frac{t^b}{\Delta(t)}
                 \prod_{a\in G\setminus\{t\}}(X-a),\\
 0&=\sum_{t\in G}t^b/\Delta(t).
 \end{aligned}
\end{equation}
The interpolant agrees at every node and has degree at most $2A$,
so the root bound proves the identity. For a monomial $X^\beta$ of
total degree below $2Ad$, some $\beta_j<2A$. Its weighted sum in
\eqref{eq:ard-grid} factors into $d$ one-variable sums, and this
factor vanishes. Linearity proves the first assertion. If just one
summand is nonzero, the sum is nonzero, giving the degree bound.
\end{proof}

For products of affine forms, the single-point bound recovers
the hyperplane covering result of \citet{alon1993covering}
on the cube and its grid extension~\citep[Theorem~6.1(c)]{bishnoi2018zeros}.
We use the coefficient identity to compare two pairs of points
on the surviving line.

\begin{lemma}[Two costs of exact prediction]\label{lem:ard-adapt}
For any capacity, every exact deterministic learner needs at least
\begin{equation}\label{eq:ard-two-lower}
 \max\{L_A,\,2A(d-1)+1+2\cdot\mathbf 1\{A\ge2\}\}
\end{equation}
calls in the worst case, even for predictions restricted to $H_A$.
\end{lemma}
\begin{proof}
\emph{One ratio.}
On the first swap and one edit put $(q,p)$ for every reduced ratio
$p/q$ counted by $L_A$. Set all other entries to zero. Include one
more input $(0,1)$ on these positions. The first $L_A$ outputs
are distinct by Lemma~\ref{lem:ard-horizon}, and the last is $\bot$.
Each query restricts to a linear form in this plane. A zero form
is uninformative. Every other form vanishes on at most one of these
directions. Answer unequal whenever a remaining input permits it.
Each answer eliminates at most one input, so reducing $L_A+1$
outputs to one costs at least $L_A$ calls.

\emph{One surviving line.}
Restart with every $z\in G^d$ satisfying $z_1\ne0$. Again answer
unequal whenever possible. An equality is forced on the entire
surviving set and removes no input. Let $\mathcal N$ index the
unequal replies, $e$ count the equal replies and $c^{(i)}$ be the
$i$th query. Determinism ensures that inputs consistent with these
replies reach the same leaf. Form the homogeneous polynomial
\begin{equation}\label{eq:ard-polynomial}
 \begin{aligned}
 P(X)&=X_1^{\mathbf 1\{e>0\}}
              \prod_{i\in\mathcal N}(c^{(i)})^\top X,\\
 \tau&=\deg P=|\mathcal N|+\mathbf 1\{e>0\}\\
 &\le |\mathcal N|+e .
 \end{aligned}
\end{equation}
For $z_1\ne0$, surviving is equivalent to $P(z)\ne0$ by induction
over the replies. All survivors have the same primitive direction
$w$ with $w_1>0$. If $e>0$, the extra factor vanishes on the
slice $z_1=0$. If $e=0$, any point in that slice with $P(z)\ne0$
would give the identical all-unequal transcript. Its output must
differ, since its direction differs when $R\ne0$ and its output is
$\bot$ when $R=0$. Thus $P$ vanishes there as well.

Let $K_0=\lfloor A/\|w\|_\infty\rfloor$.
Every integer point on the line is an integer multiple of $w$,
since an integer combination of its coordinates equals one by
coprimality. Set $I=\{t\in\mathbb Z:1\le |t|\le K_0\}$. Homogeneity and
the nonempty surviving set give
\begin{equation}\label{eq:ard-line}
 \begin{aligned}
 \{z\in G^d:P(z)\ne0\}
    &=\{tw:t\in I\},\\
 P(tw)&=t^\tau P(w).
 \end{aligned}
\end{equation}
Multiply $P$ by $X_1-tw_1$ for each such $t$ except $t=1$.
Exactly one grid point remains. Lemma~\ref{lem:ard-grid} yields
\begin{equation}\label{eq:ard-isolate}
 \begin{aligned}
 2Ad&\le\tau+2K_0-1,\\
 |\mathcal N|+e&\ge\tau\ge2Ad-2K_0+1\\
 &\ge 2A(d-1)+1 .
 \end{aligned}
\end{equation}

\emph{Keeping two pairs of grid points.}
Take $A\ge2$ and set $N=2A(d-1)+2$. If $\tau\le N$, then
\eqref{eq:ard-isolate} gives $2K_0\ge2A-1$. Since $K_0$ is an
integer at most $A$, equality $K_0=A$ follows. Thus $w_1=1$ and
each entry is in $\{-1,0,1\}$. Let $h$ count the nonzero entries.
Define
\begin{equation}\label{eq:ard-four}
 \begin{aligned}
 D_0(X_1)&=\prod_{j=1}^{A-2}(X_1^2-j^2),\\
 \widetilde P(X)&=P(X)X_1^{N-\tau}D_0(X_1),\\
 \deg\widetilde P&=N+2(A-2)=2Ad-2 .
 \end{aligned}
\end{equation}
The empty product is one. Only $tw$ with $|t|\in\{A-1,A\}$
contribute to \eqref{eq:ard-grid}. Since $N$ is even and
$\Delta(-t)=\Delta(t)$, opposite points contribute equally.
Cancelling $2P(w)/\Delta(0)^{d-h}$ gives
\begin{equation}\label{eq:ard-cancel}
 \sum_{t\in\{A-1,A\}}\frac{t^N D_0(t)}{\Delta(t)^h}=0 .
\end{equation}
For the two positive nodes $t$ and $t'$ distinct in $\{A-1,A\}$,
the factors left after removing $D_0(t)$ correspond to $0,-t$
and $\pm t'$. Hence
\begin{equation}\label{eq:ard-nodes}
 \begin{aligned}
 \left|\frac{\Delta(t)}{D_0(t)}\right|
 &=2t^2|t^2-(t')^2|=2t^2(2A-1),\\
 |\Delta(t)|&=(A+t)!(A-t)! .
 \end{aligned}
\end{equation}
The two summands in \eqref{eq:ard-cancel} must have equal absolute
values. By \eqref{eq:ard-nodes},
\begin{equation}\label{eq:ard-impossible}
 \left(\frac{A}{A-1}\right)^{N-2}
 =\left|\frac{\Delta(A)}{\Delta(A-1)}\right|^{h-1}
 =(2A)^{h-1}.
\end{equation}
For $A\ge3$ the reduced fraction on the left has denominator
greater than one. For $A=2$ equality requires $4(d-1)=2(h-1)$,
impossible since $h\le d$ and $d\ge2$. We conclude that
$\tau\ge N+1$, proving \eqref{eq:ard-two-lower}.
\end{proof}

For $A=1,2$ the sequential cost in \eqref{eq:ard-counts}
matches this lower bound since $L_1=3$ and $L_2=7$. Thus at every
$B\ge B_*$ the unrestricted optimum is
\begin{equation}\label{eq:ard-small-exact}
 T_{\rm adaptive}=T_{\rm seq}=
 \begin{cases}
  2d-1,&A=1,\\
  4d-1,&A=2.
 \end{cases}
\end{equation}

\begin{lemma}[Excluding lines of small height]\label{lem:ard-prune}
As $A\to\infty$, uniformly in $d$, any exact learner requires
\begin{equation}\label{eq:ard-refined-lower}
 T_{\rm adaptive}\ge 2Ad-O\bigl(\sqrt{A\log(2A)}\bigr)
\end{equation}
calls in the worst case.
\end{lemma}
\begin{proof}
A line with many grid points makes the isolation step in
\eqref{eq:ard-isolate} expensive. We exclude all such lines at
once with a low-degree homogeneous polynomial. Put
\begin{equation}\label{eq:ard-pruning-parameters}
 \begin{aligned}
 M&=\left\lfloor\sqrt{A/\log_2 A}\right\rfloor,\\
 b&=1+\lceil\log_2(2M+1)\rceil,\\
 t&=(4M+2)(b-1).
 \end{aligned}
\end{equation}
First suppose $d\ge b$. The dimension of the space of rational
homogeneous polynomials of degree $t$ in $b$ variables satisfies
\begin{equation}\label{eq:ard-pruning-dimension}
 \begin{aligned}
 \binom{t+b-1}{b-1}
 &=\prod_{j=1}^{b-1}(1+t/j)\\
 &>(4M+2)^{b-1}\\
 &=2^{b-1}(2M+1)^{b-1}\ge(2M+1)^b .
 \end{aligned}
\end{equation}
Vanishing at each integer point of $[-M,M]^b$ imposes one
linear constraint. Choose a nonzero solution $Q$ and set
$Q_0(X)=X_1Q(X_1,\ldots,X_b)$. For sufficiently large $A$,
$t+1\le2A$. Interpolating successively in each variable shows
that a polynomial of these individual degrees vanishing on $G^d$
is identically zero. Hence $Q_0$ is nonzero somewhere on $G^d$.
Wherever $Q_0(z)\ne0$, we have $z_1\ne0$ and
$\|\operatorname{prim}(z)\|_\infty>M$ by homogeneity.

Start the unequal-first adversary on this nonempty set. Multiply
$Q_0$ by the forms for its unequal answers. Forced equalities
remove no survivors, so the product is nonzero on the grid
exactly at the surviving points. They lie on a single line and
number at most $2\lfloor A/(M+1)\rfloor$. Their first coordinates
are distinct. Isolating one as in \eqref{eq:ard-isolate} gives,
with $n_-$ unequal answers,
\begin{equation}\label{eq:ard-pruned-line}
 \begin{aligned}
 2Ad&\le n_-+t+1+2\lfloor A/(M+1)\rfloor-1,\\
 n_-&\ge2Ad-t-2A/(M+1)\\
 &\ge2Ad-O\bigl(\sqrt{A\log(2A)}\bigr).
 \end{aligned}
\end{equation}
Here $t=O(M\log A)$ and $A/(M+1)\le\sqrt{A\log_2 A}$.
If $d<b$, then $2Ad=O(A\log A)$, which is below the ratio
lower bound $L_A=\Theta(A^2)$ from
Lemmas~\ref{lem:ard-adapt} and~\ref{lem:ard-coprime}
for all sufficiently large $A$.
\end{proof}

\subsection{Learning Several Effects Together}
\label{app:ard-upper}

We group equal effects and locate a tuple of distinct values
in a rational plane. The spacing of its integer points controls
how many directions remain. We analyze the integer representative
$z$ while the learner sees only equality bits.

\begin{lemma}[Counting directions in a plane]\label{lem:ard-lattice}
Let $E\subset\mathbb Q^m$ be a two-dimensional linear subspace.
For an integer basis $U=[u\ v]$ of $E\cap\mathbb Z^m$, define
the plane height
\begin{equation}\label{eq:ard-plane-height}
 H(E)=\max_{i,j}|u_i v_j-u_j v_i| .
\end{equation}
This quantity is independent of the basis. If $E$ contains a tuple
with pairwise distinct entries, $H(E)\ge m/9$. Given $E$ and a
nonzero unknown tuple in $E\cap G^m$, its direction can be found
with at most $2A+2A^2/H(E)$ calls at capacity $B_*$.
\end{lemma}
\begin{proof}
Project onto two coordinates independent on $E$. The projection is
injective on $E$ and maps $E\cap\mathbb Z^m$ to a subgroup
$\Lambda\subset\mathbb Z^2$ of rank two, since two independent
rational vectors can be scaled to integer vectors.

\emph{Counting a projected lattice.}
Choose $(a,c)\in\Lambda$ with smallest positive first entry $a$
and $(0,b)\in\Lambda$ with smallest positive second entry $b$
on the vertical axis. The latter exists by eliminating the first
coordinate between independent vectors. Division with remainder
in the first coordinate, then in the second, gives
\begin{equation}\label{eq:ard-lattice-basis}
 \Lambda=\{(a h,c h+b\ell): h,\ell\in\mathbb Z\}.
\end{equation}
A positive remainder in either step contradicts minimality.
Applied to any integer pair, the same divisions leave a unique
coset representative in $[0,a)\times[0,b)$. Thus the index is
$ab$, the absolute determinant of this basis. Any change between
integer bases has an integer inverse and determinant $\pm1$.
For $X\ge1$, first counting columns and then points in each column
yields
\begin{equation}\label{eq:ard-box-count}
 \begin{aligned}
 |\Lambda\cap[-X,X]^2|
 &\le (1+2X/a)(1+2X/b)\\
 &\le 1+4X+4X^2/(ab).
 \end{aligned}
\end{equation}

\emph{Choosing the projection.}
Lift the two basis vectors to $E\cap\mathbb Z^m$. Injectivity
makes the lifts a basis of this lattice. Changing the basis
multiplies all its two-row minors by the same sign, proving the
invariance in \eqref{eq:ard-plane-height}. Choose ordered indices
$i,j$ with determinant $H=H(E)>0$. For this projection choose
$a,b,c$ afresh as in \eqref{eq:ard-lattice-basis}, so $ab=H$.
Write the coordinate functionals on $E$ as
\begin{equation}\label{eq:ard-plane-rows}
 z_\ell=\alpha_\ell z_i+\beta_\ell z_j,\qquad
 |\alpha_\ell|,|\beta_\ell|\le1 .
\end{equation}
Cramer's rule gives the two bounds by maximality of the minor.
Evaluating at the lifts of $(0,b)$ and $(a,c)$ shows that
$b\beta_\ell$ and $a\alpha_\ell+c\beta_\ell$ are integers.
There are at most $2b+1$ choices for $\beta_\ell$ and then
$2a+1$ for $\alpha_\ell$. A tuple of distinct entries forces all
coefficient pairs to differ. Hence
\begin{equation}\label{eq:ard-plane-large}
 m\le(2a+1)(2b+1)\le9ab=9H .
\end{equation}

\emph{Testing directions.}
A nonzero projected pair $(v_1,v_2)$ represents one candidate
line. Test it with the primitive form of $v_2 e_i-v_1 e_j$,
using at most $B_*$ copies by the basic tests. Injectivity lifts
a match to a unique direction in $E$. Opposite pairs yield the
same test. By \eqref{eq:ard-box-count} at $X=A$, deleting zero
and pairing opposites leaves at most
$(4A+4A^2/H)/2$ tests.
\end{proof}

\begin{lemma}[Extending a plane]\label{lem:ard-planes}
Let $H=H(E)$ and $L\ge1$ be an integer. In $E\times\mathbb Q$
one can test membership in every rational plane of height at most
$L$ with at most
\begin{equation}\label{eq:ard-plane-list}
 \begin{aligned}
 &(2L+1)^2+\lfloor L/H\rfloor(1+4L+4L^2/H)\\
 &\qquad=O(L^2+L^3/H^2)
 \end{aligned}
\end{equation}
calls, each using at most $3L$ copies.
\end{lemma}
\begin{proof}
Use the basis and maximizing rows of Lemma~\ref{lem:ard-lattice}.
Write a point as $(z,y)$ with $z=U(s_1,s_2)^\top$.
The projection of a plane onto $E$ has dimension one when it
contains the new axis and dimension two otherwise.

\emph{Planes containing the new axis.}
Such a plane has an integer basis given by the new unit vector
and $(w,0)$, with $w$ primitive in $E\cap\mathbb Z^m$. All
integer points in the plane project to integer multiples of $w$.
The height of the plane is
$\|w\|_\infty$. The pair $(w_i,w_j)$ determines $w$, so enumerating
$[-L,L]^2\cap\mathbb Z^2$ suffices. Keep nonzero primitive integer
lifts of height at most $L$. Each test $w_jz_i-w_i z_j=0$ costs at
most $2L$ copies.

\emph{Graphs over the old plane.}
Every remaining plane has a unique description
$qy=a s_1+b s_2$ with integers $q>0,a,b$ and $\gcd(a,b,q)=1$.
Since $U$ is an integer lattice basis, integer points correspond
exactly to integer parameters satisfying
$a s_1+b s_2\equiv0\pmod q$. The map to residues modulo $q$ is
onto by coprimality. Its kernel has index $q$. By the lattice
argument above, choose a basis matrix $C$ for the kernel with
$\det C=q$. An integer basis for the graph is
\begin{equation}\label{eq:ard-graph-basis}
 \begin{pmatrix}u&v\\ a/q&b/q\end{pmatrix}C .
\end{equation}
Each old minor is multiplied by $q$. Pairing row $\ell$ with the
new row gives $p_\ell=u_\ell b-v_\ell a$. Thus the necessary and
sufficient height conditions are
\begin{equation}\label{eq:ard-graph-minors}
 qH\le L,\qquad \max_\ell |p_\ell|\le L .
\end{equation}
The map $(a,b)\mapsto(p_i,p_j)$ has determinant $H$. Its image
on integer pairs has index $H$ and, by \eqref{eq:ard-box-count},
at most $1+4L+4L^2/H$ points in the box. Invert the map there,
enumerate $q\le L/H$ and check all remaining minors and the gcd.
For each retained graph the membership test is
\begin{equation}\label{eq:ard-graph-test}
 qH y=H(a s_1+b s_2)=-p_j z_i+p_i z_j .
\end{equation}
The last equality follows by expanding $z_i,z_j$. The three
coefficients cost at most $3L$ copies. Adding the two counts proves
\eqref{eq:ard-plane-list}.
\end{proof}

\begin{proposition}[Adaptive upper bound]\label{prop:ard-leading}
An absolute constant $C$ suffices for every $B\ge B_*$ in
\begin{equation}\label{eq:ard-adaptive-sharp}
 T_{\rm adaptive}\le
 \min\{L_A+2A(d-2),\,D_{A,d}+C A^{3/2}\}.
\end{equation}
\end{proposition}
\begin{proof}
Proposition~\ref{prop:ard-count} gives the first bound. It also
gives the second for $A<7$ after increasing $C$, since the excess
over $2A(d-1)$ is at most $L_A-2A$. Take $A\ge7$, $n=d-1$,
$L=\lfloor\sqrt A\rfloor$ and $k=2L+2$. In particular $k-1\le2A$.
We recover the entire direction and return $\bot$ if its swap
block vanishes.

\emph{Grouping entries.}
Scan in order. Compare each entry to the distinct representatives
using $e_i-e_j$. Record a match for later substitution. Add each
new value and stop at $k$ distinct values if reached.

\emph{Fewer than $k$ values.}
Grouping takes at most $(k-1)n$ calls. Recover the representatives
by Proposition~\ref{prop:ard-count} with $s=0$ and copy their values
back. One unit test handles a single representative. Thus the
total cost $T_{<k}$ satisfies
\begin{equation}\label{eq:ard-few}
 \begin{aligned}
 T_{<k}
 &\le (k-1)n+L_A+1+k(2A+1),\\
 L_A+(k-1)n
 &\le D_{A,d}+\frac{(k-1)L_A}{2A}.
 \end{aligned}
\end{equation}
For the second inequality, when $2An\le L_A$ substitute
$n\le L_A/(2A)$. Otherwise subtract $2An$ and use
$L_A-(2A-k+1)n\le L_A-(2A-k+1)L_A/(2A)$.
Since $L_A\le1+2A^2$, the excess above $D_{A,d}$ is $O(kA)$.

\emph{At least $k$ values.}
Let $j$ be the number of scanned entries. The $k$ representatives
are distinct, hence the first two form a nonzero tuple. Starting
from $E_2=\mathbb Q^2$, maintain a plane $E_m$ containing the
first $m$ representatives. At each extension use
Lemma~\ref{lem:ard-planes} with $3L\le B_*$. On a match take
the first matching plane as $E_{m+1}$. By
\eqref{eq:ard-plane-list} and $H(E_m)\ge m/9$, the cost $C_E$
of these searches, including a possible last miss, satisfies
\begin{equation}\label{eq:ard-plane-sum}
 \begin{aligned}
 C_E&\le\sum_{m=2}^{k-1}\left(14L^2+\frac{324L^3}{m^2}\right)\\
 &\le14kL^2+324L^3=O(L^3),
 \end{aligned}
\end{equation}
using $m^{-2}\le1/(m-1)-1/m$ for $m\ge2$.

If all searches succeed, $H(E_k)\ge k/9$. Recover the direction
in $O(A+A^2/k)$ calls by Lemma~\ref{lem:ard-lattice}. Its primitive
height $M$ satisfies $2M+1\ge k$ because all entries are distinct.

\emph{The first unsuccessful search.}
Suppose the step from $m$ to $m+1$ finds no plane of height at most
$L$. The old tuple has primitive height greater than $L$, since its
line together with the new axis would otherwise have been found.
Take the maximizing coordinates $i,j'$ of $E_m$ and the new entry
$y$. These three coordinate functions are independent on
$E_m\times\mathbb Q$. We seek a single integer relation on their
unknown values. For $J=\lfloor\sqrt{3A}\rfloor$,
\begin{equation}\label{eq:ard-three}
 \begin{aligned}
 (J+1)^3&>3A(J+1)>3AJ+1,\\
 3J&\le 2A-1 \qquad (A\ge7).
 \end{aligned}
\end{equation}
The second bound uses $3\sqrt{3A}\le2A-1$ for $A\ge8$, and $J=4$ at $A=7$.
The $(J+1)^3$ coefficient triples in $\{0,\ldots,J\}^3$
produce at most $3AJ+1$ distinct integer sums. Two triples
must give the same sum. Enumerate the nonzero
differences in $[-J,J]^3$ until a relation holds. This takes
at most $(2J+1)^3-1=O(A^{3/2})$ calls within capacity.
Independence ensures that the kernel in $E_m\times\mathbb Q$
is a plane. Its height exceeds $L$ by the failed search. Recover
the extended direction in $O(A+A^2/L)$ further calls. Its primitive
height is at least that of the old tuple, since restricting the new
integer representative gives a nonzero integer multiple of the old
one. This ends the plane search, so the three-coordinate search
occurs at most once.

\emph{Completing the direction.}
In both cases we know the direction of $m_0$ representatives with
primitive height $M\ge L$. Append the other $k-m_0$ representatives
followed by the $d-j$ unscanned entries. Proposition~\ref{prop:ard-remaining}
applies to this reordered list by ignoring previous queries and
using the known direction. With $t=k-m_0+d-j$ the additional cost is
\begin{equation}\label{eq:ard-tail}
 \begin{aligned}
 V_t^0(M)&\le2At+2S_A(\lfloor A/M\rfloor)\\
 &\le2At+2A\lfloor A/M\rfloor\\
 &\le2At+2A^2/L .
 \end{aligned}
\end{equation}
Fill in repeated entries and restore the original order before
normalizing. The grouping cost is at most $(k-1)(j-1)$. Combining
the bounds, this branch uses
\begin{equation}\label{eq:ard-many}
 \begin{aligned}
 T_{\ge k}
 &\le 2A(j-1)+2A(k-m_0+d-j)\\
 &\quad+O(L^3+A^{3/2}+A^2/L)\\
 &\le 2A(d-1)+O(A^{3/2}).
 \end{aligned}
\end{equation}
The bound for fewer than $k$ values and $k=O(\sqrt A)$ complete
the proof.
\end{proof}

\subsection{The Cost of Fixing Queries in Advance}
\label{app:ard-nonadaptive}
A fixed list must distinguish every pair of directions before
seeing any replies. We first count the ratios that such a list
must test. Write $\mathcal R_A=\{(u,v)\in\{1,\ldots,A\}^2:\gcd(u,v)=1\}$
and $\zeta(2)=\sum_{j\ge1}j^{-2}$.

\begin{lemma}[Counting reduced ratios]\label{lem:ard-coprime}
The list length \mbox{satisfies}
\begin{equation}\label{eq:ard-coprime}
 L_A=1+2|\mathcal R_A|
     =\frac{2A^2}{\zeta(2)}+O(A\log(2A)).
\end{equation}
\end{lemma}
\begin{proof}
Let $\mu(h)$ vanish on integers with a squared prime factor and
equal $(-1)^b$ on products of $b$ distinct primes, including
$\mu(1)=1$. Expansion over subsets of the prime divisors gives
$\sum_{h\mid n}\mu(h)=\mathbf 1\{n=1\}$. Absolute convergence
therefore permits the rearrangement
\begin{equation}\label{eq:ard-mobius}
 \begin{aligned}
 \zeta(2)\sum_{h\ge1}\frac{\mu(h)}{h^2}
 &=\sum_{n\ge1}\frac{1}{n^2}\sum_{h\mid n}\mu(h)=1,\\
 \left|\sum_{h>A}\frac{\mu(h)}{h^2}\right|
 &\le\sum_{h>A}h^{-2}\le\int_A^\infty t^{-2}\,dt=A^{-1}.
 \end{aligned}
\end{equation}
Set $n_h=\lfloor A/h\rfloor$. Expanding the gcd indicator
and using $0\le (A/h)^2-n_h^2\le 2A/h$ yields
\begin{equation}\label{eq:ard-list-error}
 \begin{aligned}
 |\mathcal R_A|&=\sum_{h\le A}\mu(h)n_h^2,\\
 \left||\mathcal R_A|-\frac{A^2}{\zeta(2)}\right|
 &\le2A\sum_{h\le A}h^{-1}+A\\
 &\le 2A(1+\log A)+A .
 \end{aligned}
\end{equation}
Each pair contributes both signs and zero occurs once.
\end{proof}

To count how many ratios a single query can test across different
pairs, assign each ratio the weight
\begin{equation}\label{eq:ard-weight}
 w_B(u,v)=\frac{uv}{B}
 \left(\frac1{B-u}+\frac1{B-v}\right).
\end{equation}

\begin{proposition}[Fixed query lists]\label{prop:ard-static}
Let $K=s(2d-s-1)/2$, $a=\max\{1,A-1\}$ and
$Z_B=2\sum_{(u,v)\in\mathcal R_A}w_B(u,v)$. At $B\ge B_*$,
\begin{equation}\label{eq:ard-static}
 \begin{aligned}
 K\bigl(Z_B-w_B(A,a)\bigr)
 &\le T_{\rm nonadaptive}\\
 &\le d+K(L_A-2).
 \end{aligned}
\end{equation}
At $B=B_*$ the rate is $\Theta(d^2A^2)$, even when prediction is
required only for $R\ne0$.
\end{proposition}
\begin{proof}
There are $K$ pairs containing at least one swap.
Each swap contributes at most two distinct edits, so $s\ge d/3$.
Since $d/3\le s\le d-2$ and $s(2d-s-1)/2$ increases on
$[0,d-2]$, we have
\begin{equation}\label{eq:ard-supports}
 \begin{aligned}
 K&=\frac{s(2d-s-1)}2\ge\frac{5d^2-3d}{18}\\
 &\ge\frac{2d^2}{9},\qquad K\le\binom d2 .
 \end{aligned}
\end{equation}

\emph{What each pair needs.}
On a pair $i<j$ containing a swap, place $(u,\pm v)$ for all
$(u,v)\in\mathcal R_A$, with zeros elsewhere. All directions have
$R\ne0$ and require different predictions by
Lemma~\ref{lem:ard-horizon}. Call a test a hit on such a direction
if it gives equality and has a nonzero restriction to the pair.

Tests zero on the pair are constant. Every other test hits at most
one direction on it. If two directions receive no hit, their
transcripts coincide. Thus at most one direction per pair can be
missed. Count each signed direction on its pair with weight
$w_B(u,v)$. The weight is positive and increasing in both
arguments. Its largest value on $\mathcal R_A$ is $w_B(A,a)$
since $(A,A)$ is excluded for $A>1$ and $(A,a)$ is coprime.
Thus the total weight that must be hit is at least the left side
of \eqref{eq:ard-static}.

\emph{What one query covers.}
Write $b_i=|c_i|$. On any hit both coefficients are nonzero,
$u\le b_j$ and $v\le b_i$ by coprimality. Monotonicity bounds the
weight by $w_B(b_i,b_j)$.

Sum the two terms of this weight at
their respective endpoints, counting at most one hit per pair.
A query supported on one entry has no hits. In all cases
\begin{equation}\label{eq:ard-coverage}
 \begin{aligned}
 \sum_{\rm hits}w_B(u,v)
 &\le\sum_{i:\,0<b_i<B}\frac{b_i}{B}
             \frac{\sum_{j\ne i}b_j}{B-b_i}\\
 &\le\sum_{i:\,0<b_i<B}\frac{b_i}{B}
 \le\frac{\|c\|_1}{B}\le1 .
 \end{aligned}
\end{equation}
This gives the lower bound. At $B=B_*$ the pair $(A,a)$ alone
attains weight one with a single matching query.

\emph{A sufficient list.}
Ask all $d$ unit tests. For each of the $K$ pairs, ask the basic
ratio tests for all but one of the $L_A-1$ nonzero ratios.
These queries are fixed before seeing any replies. If all swaps
vanish, return $\bot$. Otherwise select a nonzero swap from the
unit replies. Its ratios with every nonzero entry are known, since
a missing ratio is inferred when all tested ratios fail. This
determines the whole direction and proves the upper bound.

\emph{Leading constants at the capacity threshold.}
For $A\ge2$ take $B=2A-1$ and define
\begin{equation}\label{eq:ard-density}
 f(x,y)=\frac{xy}{2}
 \left(\frac1{2-x}+\frac1{2-y}\right),\qquad
 I=\int_{[0,1]^2} f .
\end{equation}
Replacing $B/A=2-1/A$ by $2$ in the scaled weight changes it by
$O(1/A)$ uniformly, since all scaled denominators are at least
$1/2$ and the derivative in $B/A$ is bounded. Thus
$w_B(u,v)=f(u/A,v/A)+O(1/A)$. For $1\le h\le A$, partition
the unit square into squares of side $h/A$ and two residual strips.
The gradient of $f$ is bounded, so each full square has oscillation
$O(h/A)$. The strips have total area at most $2h/A$. Consequently
\begin{equation}\label{eq:ard-quadrature}
 \left|\sum_{i,j=1}^{n_h} f(ih/A,jh/A)
         -(A/h)^2 I\right|\le C A/h
\end{equation}
for an absolute constant $C$, with $n_h=\lfloor A/h\rfloor$.
Expanding the coprimality indicator and using \eqref{eq:ard-mobius}
yields
\begin{equation}\label{eq:ard-weight-sum}
 \begin{aligned}
 Z_B
 &=2\sum_{h\le A}\mu(h)
      \sum_{i,j=1}^{n_h} f(ih/A,jh/A)+O(A)\\
 &=2A^2 I\sum_{h\le A}\frac{\mu(h)}{h^2}
      +O\left(A\sum_{h\le A}\frac1h\right)\\
 &=\frac{2A^2 I}{\zeta(2)}+O(A\log(2A)).
 \end{aligned}
\end{equation}
Symmetry gives $2I=\int_0^1 x/(2-x)\,dx=2\log 2-1$.
Since $w_B(A,a)=1$, \eqref{eq:ard-supports} and
Lemma~\ref{lem:ard-coprime} give, for $E_A=C'A\log(2A)$
with an absolute constant $C'>0$,
\begin{equation}\label{eq:ard-static-asymp}
 \frac{2IA^2}{\zeta(2)}-E_A
 \le \frac{T_{\rm nonadaptive}}{K}
 \le \frac{2A^2}{\zeta(2)}+E_A .
\end{equation}
For bounded $A$ the two signs of $(A,a)$ already force weight
at least one per pair after a single omission. Together with
$K=\Theta(d^2)$ this proves the stated rate.
\end{proof}

\subsection{Why the Factor of Two Is Sharp}
\label{app:ard-conclusion}
\begin{proof}[Proof of Theorem~\ref{thm:ard}]
Lemma~\ref{lem:ard-horizon} proves the equivalence on $R\ne0$.
Lemma~\ref{lem:ard-swaps} proves the obstruction for missing edits.
For a capacity lower bound with the full list, use $(A,\pm a)$
on the first swap and one edit, with $a=\max\{1,A-1\}$, setting
all other entries to zero. Separating these directions requires
a query orthogonal to precisely one. Since $\gcd(A,a)=1$, its
restriction to the two coordinates is $t(a,\mp A)$ with a nonzero
integer $t$. Thus
\begin{equation}\label{eq:ard-capacity}
 B\ge\|c\|_1\ge |t|(a+A)\ge a+A=B_* .
\end{equation}
Below this threshold every legal query gives the same bit under
both rules. Induction yields identical adaptive transcripts. At $B\ge B_*$
Propositions~\ref{prop:ard-remaining} and~\ref{prop:ard-count}
give sufficiency and both sequential optima. Proposition~\ref{prop:ard-static} gives the fixed-list
rate at the threshold. The lower bounds use only predictions up to
$H_A$, while the upper bounds supply predictions at every size.

For the adaptive comparison, write $n=d-1$ and $D=D_{A,d}$.
From \eqref{eq:ard-counts},
\begin{equation}\label{eq:ard-factor}
 \begin{aligned}
 T_{\rm adaptive}\le T_{\rm seq}\le W_{\rm prefix}
 &=L_A+2An+n-2A\\
 &\le 2D\le 2T_{\rm adaptive}.
 \end{aligned}
\end{equation}
For $n\le2A$ discard $n-2A\le0$ and bound each remaining term
by $D$. For $n>2A$ use
\begin{equation}\label{eq:ard-large-d}
 \begin{aligned}
 L_A-2A&\le1+2A^2-2A\\
 &\le 2A(2A-1)\le n(2A-1),
 \end{aligned}
\end{equation}
so that $L_A+n-2A\le2An$. The last inequality in
\eqref{eq:ard-factor} follows from Lemma~\ref{lem:ard-adapt}.

Lemma~\ref{lem:ard-adapt} and Proposition~\ref{prop:ard-leading}
give $0\le T_{\rm adaptive}-D\le C A^{3/2}$ uniformly.
Divide by $D\ge L_A$ and apply Lemma~\ref{lem:ard-coprime} to get
\begin{equation}\label{eq:ard-relative}
 \begin{aligned}
 0\le\frac{T_{\rm adaptive}}{D}-1
 &\le\frac{C A^{3/2}}{L_A}\\
 &=O\left(A^{-1/2}\right).
 \end{aligned}
\end{equation}
Also $|n-2A|/D\le 1/(2A)+2A/L_A=O(1/A)$.
Write $W=W_{\rm prefix}$ and $T=T_{\rm adaptive}$. Using $W\le2D$
once more gives
\begin{equation}\label{eq:ard-ratio-error}
 \begin{aligned}
 \left|\frac WT-\frac{L_A+2An}{D}\right|
 &\le\frac{|n-2A|}{D}+\frac WD\frac{T-D}{T}\\
 &\le \frac{|n-2A|}{D}+2\frac{T-D}{D}\\
 &=O\left(A^{-1/2}\right).
 \end{aligned}
\end{equation}
The second fraction inside the absolute value equals
$1+\min\{L_A,2An\}/D$. Moreover, \eqref{eq:ard-counts} gives
\begin{equation}\label{eq:ard-confirm-gap}
 0\le\frac{W-T_{\rm seq}}{T}
 =\frac{n}{T}\le\frac{1}{2A}.
\end{equation}
Thus as $A\to\infty$ both ratios tend to two when $2An/L_A\to1$
and to one when $\min\{L_A,2An\}/D\to0$. For fixed $A$,
Lemma~\ref{lem:ard-adapt} and \eqref{eq:ard-counts} give
$T_{\rm adaptive}=2An+O_A(1)$. It follows that
\begin{equation}\label{eq:ard-fixed-limit}
 \begin{aligned}
 \lim_{d\to\infty}\frac{T_{\rm seq}}{T_{\rm adaptive}}&=1,\\
 \lim_{d\to\infty}\frac{W_{\rm prefix}}{T_{\rm adaptive}}
 &=\frac{2A+1}{2A}.
 \end{aligned}
\end{equation}

Finally choose $s$ to be the nearest positive integer to
$(1+L_A/(2A))/3$. Retain $s$ swaps in distinct rows and distinct
columns, so $d=3s$. Such a set is realized on a complete grid by
a single row-additive candidate with zero boundary scores,
zero scores on the chosen cells and one on every other interior
cell. It predicts exactly the desired swap ties. With this choice
\begin{equation}\label{eq:ard-crossover}
 \begin{aligned}
 |2A(d-1)-L_A|&\le3A \quad\text{for large }A,\\
 \frac{\min\{L_A,2A(d-1)\}}{D}
 &\ge 1-\frac{3A}{L_A}\longrightarrow1 .
 \end{aligned}
\end{equation}
Equation~\eqref{eq:ard-ratio-error} now gives a ratio tending to
two. Hence no smaller uniform constant can replace two in
\eqref{eq:ard-factor}.
\end{proof}

\paragraph{Standalone recovery.}
For an arbitrary list of $d\ge2$ contrasts admitting every vector
in $G^d$, require the primitive direction including zero.
The capacity construction uses the first two coordinates.
In Lemma~\ref{lem:ard-adapt} all lines and the origin now have
distinct outputs, so the argument with the excluded first-coordinate
slice still applies. Set $s=0$ in Algorithm~\ref{alg:ard} and omit the final swap
check in the learner of Proposition~\ref{prop:ard-leading}. For fixed queries all $\binom d2$
pairs qualify, and any nonzero coordinate supplies the reference.
Thus the capacity, adaptive bounds and fixed-list rate carry over.
At $d=1$ one unit test distinguishes zero from the unique nonzero
direction, and no learner can distinguish them without a call.

\subsection{How Short Can the Prediction Tables Be?}
\label{app:ard-short-tables}
Lemma~\ref{lem:ard-horizon} gives the table length needed to identify
a direction. We now ask when the size of the prediction
tables alone forces the full capacity $B_*$. Let $B_{\min}(h,S)$ be the least capacity for solving
\eqref{eq:ard-target} when each prediction table has at most $h$
records. The service still answers \eqref{eq:ard-oracle}.

\begin{proposition}[Table length forcing full capacity]
\label{prop:ard-short}
The smallest positive $h$ for which $B_{\min}(h,S)=B_*$
holds for every nonempty retained set $S$ is
$h_0=\max\{1,A-1\}$.
\end{proposition}
\begin{proof}
Full recovery suffices at $B_*$. For necessity choose any retained
cell $(i,j)$ and vary just $(R_{ij},U_i,V_j)$, setting the remaining
entries to zero. At $A=1$ take $(1,\pm1,0)$. A singleton at
$(i,j)$ ties with the reference only for the negative sign, while
all unit tests agree.

For $A\ge2$ put $a=A-1$ and take the two triples
$(A,a,a)$ and $(A,-a,-a)$. Compare $a$ copies of $(i,j)$ with
$a-1$ copies of $(i,0)$ and one reference record. The difference is
\begin{equation}\label{eq:ard-short-witness}
 \begin{aligned}
 &a(f_{ij}-f_{00})-(a-1)(f_{i0}-f_{00})\\
 &\qquad =aR_{ij}+U_i+aV_j\\
 &\qquad =aA\pm a(1+a).
 \end{aligned}
\end{equation}
Only the negative sign gives a tie. Any separating query with
coefficients $(c_R,c_U,c_V)$ on these entries must satisfy
$A|c_R|=a|c_U+c_V|>0$. Since $\gcd(A,a)=1$,
\begin{equation}\label{eq:ard-short-capacity}
 \begin{aligned}
 \|c\|_1&\ge |c_R|+|c_U|+|c_V|\\
 &\ge |c_R|+|c_U+c_V|\ge a+A=B_* .
 \end{aligned}
\end{equation}
This proves necessity for every $h\ge h_0$.

To prove minimality of the uniform threshold, take $A\ge3$,
$1\le h<A-1$ and a single retained swap. Then $d=3$. Ask every
query of cost at most $2A-2$. Consider any two compatible integer
vectors $z,z'$. Unit tests fix the support and the stopping decision.
If their directions coincide, all required predictions agree.
Otherwise at least one pair of nonzero coordinates has different
ratios. In both vectors the reduced numerator and denominator
magnitudes of that pair must sum to more than $2A-2$, since
testing either shorter ratio would distinguish the two vectors.
Coprimality and the height bound force magnitudes $A,A-1$.
Their common multiplier has magnitude one. Any third nonzero entry
must change its ratio with at least one member of the pair, since
two unchanged ratios would fix the ratio within the pair. It too
has magnitude in $\{A-1,A\}$.

Tests $e_i\pm e_j$ now fix the partition into two magnitude classes
and all relative signs within each class. For a prediction comparison
let $c$ be the differences in interior counts, nonreference row
counts and nonreference column counts. Then $\|c\|_\infty\le h$
and a tie under $z$ requires
\begin{equation}\label{eq:ard-two-classes}
 AP+(A-1)Q=0,\qquad (A-1)\mid P,\quad A\mid Q ,
\end{equation}
where $P,Q$ sum the coefficients within the two classes with the
signs of their entries in $z$. At least one class is a singleton.
Its sum has magnitude at most $h<A-1$, so divisibility forces it
to vanish. The equation forces the other sum to vanish as well.
Both sums stay zero under changes of class scales and common signs,
so $z'$ gives a tie. Interchanging the vectors proves the converse.
Thus returning the predictions of any consistent vector works at
$2A-2<B_*$. For $A\le2$ there is no smaller positive length to
consider.
\end{proof}

\begin{table*}[!t]
\centering
\small
\setlength{\tabcolsep}{4pt}
\begin{tabular}{W{l}{107.8pt}W{r}{61pt}W{r}{55pt}W{r}{52pt}W{r}{66pt}*{2}{W{r}{54pt}}}
\toprule
\grouprow \multicolumn{7}{l}{\textbf{(a) Selecting a draft without feedback}\quad SQL execution accuracy (\%), \citet[Table~2]{li2026dpc}} \\
Source & Pool & Random & Exec.-guided & Voting & Choice & DPC \\
\midrule
BIRD Mini-Dev & 57.6 & 37.0 & 44.4 & 46.4 & 43.6 & 47.6 \\
Spider 1.0 test & 84.8 & 72.3 & 75.0 & 76.5 & 74.8 & 77.5 \\
\midrule
\grouprow \multicolumn{7}{l}{\textbf{(b) Blind trials by magnitude count, 7B}\quad Rule pass rates on pool misses (\%)} \\
Source and magnitudes & Trials & Pool (\%) & Misses & Resampling & \textbf{Ours} & $\Delta$ Miss \\
\midrule
FDABench2, 0 & 40 & 82.50 & 7 & 28.57 & \textemdash & \textemdash \\
FDABench2, 1 & 185 & 35.68 & 119 & 21.01 & 74.79 & 53.78 \\
FDABench2, $\geq 2$ & 175 & 12.00 & 154 & 10.39 & 44.16 & 33.77 \\
\addlinespace[2pt]
BIRD-Interact, 0 & 40 & 77.50 & 9 & 22.22 & \textemdash & \textemdash \\
BIRD-Interact, 1 & 190 & 33.16 & 127 & 16.54 & 67.72 & 51.18 \\
BIRD-Interact, $\geq 2$ & 270 & 11.85 & 238 & 10.08 & 36.97 & 26.89 \\
\midrule
\grouprow \multicolumn{7}{l}{\textbf{(c) Blind trials across all magnitudes}\quad Conditional rule pass rates (\%)} \\
& & & \multicolumn{2}{c}{Cubes + resampling} & \multicolumn{2}{c}{\textbf{Ours}} \\
\cmidrule(lr){4-5}\cmidrule(lr){6-7}
Source & Backbone & Pool (\%) & Hit & Miss & Hit & Miss \\
\midrule
FDABench2 & 7B & 30.00 & 87.50 & 15.36 & 0.83 & 56.43 \\
FDABench2 & 14B & 33.50 & 88.06 & 16.17 & 0.75 & 62.78 \\
FDABench2 & 30B-A3B & 37.00 & 87.84 & 17.46 & 0.68 & 69.84 \\
\addlinespace[2pt]
BIRD-Interact & 7B & 25.20 & 84.92 & 12.57 & 0.79 & 46.79 \\
BIRD-Interact & 14B & 29.00 & 84.14 & 14.08 & 0.69 & 54.08 \\
BIRD-Interact & 30B-A3B & 32.40 & 83.95 & 14.79 & 0.62 & 60.65 \\
\bottomrule
\end{tabular}
\caption{Coverage of the five initial drafts. Pool is the percentage of trials with at least one correct draft.
Panel (a) uses published execution accuracy on a single database. Panels (b) and (c) require all 96 comparisons to be correct.
In (b), $\Delta$ Miss measures our gain over Cubes with resampling in percentage points. Dashes mark unreported results.
Panels (a) and (b) use Qwen2.5-Coder-7B-Instruct. In (c), pool coverage and resampling hit rates follow from the five-seed aggregates.}
\label{tab:pools}
\end{table*}

\newcommand{\SweepTable}{%
\begin{table*}[!t]
\centering
\small
\setlength{\tabcolsep}{3pt}
\renewcommand{\arraystretch}{1.2}
\begin{tabular}{*{3}{W{r}{12pt}}*{2}{W{r}{37pt}}*{4}{W{r}{33pt}}*{5}{W{r}{35.96pt}}}
\toprule
\multicolumn{3}{c}{Setting} & \multicolumn{2}{c}{Dictionary} &
\multicolumn{2}{c}{Mean calls\,\downcost} & \multicolumn{2}{c}{Mean copies\,\downcost} &
\multicolumn{5}{c}{Exact recovery within both limits (\%)\,\upscore} \\
\cmidrule(lr){1-3}\cmidrule(lr){4-5}\cmidrule(lr){6-7}\cmidrule(lr){8-9}\cmidrule(lr){10-14}
$d$ & $A$ & $B$ & Targets & Queries & Fixed & \textbf{Ours} & Fixed & \textbf{Ours} & Static & GBS & EC$^2$ & Fixed & \textbf{Ours} \\
\midrule
2 & 1 & 2 & 5 & 4 & 2.60 & 2.60 & 3.20 & 3.20 & 100.0 & 100.0 & 100.0 & 100.0 & 100.0 \\
2 & 2 & 3 & 9 & 8 & 4.33 & 4.33 & 7.78 & 7.78 & 100.0 & 100.0 & 100.0 & 100.0 & 100.0 \\
2 & 3 & 5 & 17 & 20 & 8.18 & 8.18 & 22.12 & 22.12 & 0.0 & 58.8 & 58.8 & 58.8 & 58.8 \\
2 & 4 & 7 & 25 & 36 & 12.12 & 12.12 & 41.12 & 41.12 & 0.0 & 40.0 & 40.0 & 36.0 & 36.0 \\
\midrule
3 & 2 & 3 & 50 & 25 & 7.86 & 7.70 & 14.92 & 14.76 & 0.0 & 100.0 & 100.0 & 100.0 & 100.0 \\
3 & 3 & 5 & 146 & 97 & 14.12 & 12.80 & 38.79 & 35.45 & 0.0 & 67.1 & 67.1 & 53.4 & 52.1 \\
3 & 4 & 7 & 290 & 241 & 20.58 & 17.91 & 69.92 & 60.63 & 0.0 & 34.1 & 34.1 & 27.6 & 25.2 \\
3 & 5 & 9 & 578 & 481 & 33.40 & 26.67 & 150.07 & 119.72 & 0.0 & 16.8 & 17.1 & 13.0 & 11.9 \\
3 & 6 & 11 & 866 & 865 & 39.76 & 31.83 & 193.89 & 154.15 & 0.0 & 11.4 & 11.4 & 8.7 & 8.0 \\
3 & 7 & 13 & 1,442 & 1,393 & 59.20 & 44.08 & 361.13 & 267.88 & 0.0 & 6.7 & 6.9 & 5.2 & 4.8 \\
3 & 8 & 15 & 2,018 & 2,065 & 72.30 & 52.79 & 487.58 & 352.73 & 0.0 & 4.9 & 4.9 & 3.7 & 3.4 \\
\midrule
4 & 2 & 3 & 273 & 56 & 11.19 & 10.78 & 21.52 & 21.11 & 0.0 & 100.0 & 100.0 & 98.5 & 100.0 \\
4 & 3 & 5 & 1,121 & 312 & 19.86 & 16.78 & 54.79 & 47.12 & 0.0 & 82.7 & 82.7 & 51.7 & 53.9 \\
4 & 4 & 7 & 2,929 & 1,032 & 28.79 & 22.81 & 97.60 & 77.35 & 0.0 & 38.5 & 38.5 & 26.0 & 21.7 \\
\midrule
5 & 2 & 3 & 1,442 & 105 & 14.46 & 13.75 & 27.98 & 27.27 & 0.0 & 100.0 & 100.0 & 99.2 & 100.0 \\
\midrule
6 & 2 & 3 & 7,449 & 176 & 17.74 & 16.69 & 34.45 & 33.41 & 0.0 & 100.0 & 100.0 & 99.5 & 100.0 \\
\bottomrule
\end{tabular}
\caption{Exhaustive search over 16 settings with $B=B_*$. Targets include the zero direction. Queries count legal primitive tests up to sign.
We average costs over runs to completion. The last five columns give recovery rates within $6d$ calls and $12d$ copies. Fixed uses the first nonzero effect as its reference.}
\label{tab:sweep}
\end{table*}
}

\section{Experimental Details}
\label{app:setup}

\subsection{Sources and Hidden Tests}
\label{app:setup-data}

\paragraph{Domain split.}
Of 104 FDABench2 Semantic Tests~\citep{wang2026fdabench}
(\texttt{76c1ef80dd0a}), we reserve the five New York mobility
rules for development. We retain 80 of the other 99 rules
across 14 data spaces. The table groups the rules by
target type. We screen the 195 business intelligence
tasks in BIRD-Interact Lite~\citep{huo2026interact} and
replace the user simulator with the equality service.
Across five seeds we obtain 400 FDABench2 trials and 500
BIRD-Interact Lite trials per backbone.
\begin{center}
\small
\begin{tabular*}{\columnwidth}{@{\extracolsep{\fill}}lrrr@{}}
\toprule
FDABench2 target & Screened & Kept & Excluded \\
\midrule
Other targets & 65 & 65 & 0 \\
\texttt{AVG} & 17 & 15 & 2 \\
\texttt{MAX}/\texttt{MIN} & 4 & 0 & 4 \\
Aggregate ratios & 13 & 0 & 13 \\
\midrule
\textbf{Total} & \textbf{99} & \textbf{80} & \textbf{19} \\
\bottomrule
\end{tabular*}
\end{center}

\paragraph{Eligibility.}
We fix a group, a reference row and a target column, then
replace the group's rows with each test table. The evaluated target must
sum row contributions in exact integer units, with fixed
lookups and zero for an empty group. In schema order, we
choose the first pair of mutable rule fields that admits a
legal rectangular grid. Each axis includes the reference and up
to three other valid values in sorted order, with at least
two values in total. Rules with height above $A$ remain eligible.

\paragraph{Hidden tests.}
We use the three FDABench2 arrival scripts as row templates
and draw BIRD-Interact rows from the task database. Outside
the grid, only fresh identifiers independent of the rule vary.
We sample cells uniformly with replacement for three batches
of 8, 10 and 12 rows per table.

Let $C$ denote the difference in cell counts. We require
$\|\operatorname{prim}(\operatorname{vec}(C))\|_1>4B$.
A swap changes four counts by one and a single-field edit
changes two. Reproducing this direction would exceed the
capacity of a single call.
We take the first 32 distinct qualifying directions per batch,
then execute the reference SQL on isolated copies. Every
agent faces the same 96 pairs.

\paragraph{Agent inputs.}
Agents see the schema, constraints, legal values, reference
row, grouping key and a legacy SQL template. We mask the
target expression and rule predicates and hide identifiers,
rule cards, reference queries and tests. Fixed-grid trials
supply ordered contrasts. Blind trials hide the field pair.
Agents commit to fields and edits before testing drafts.

\subsection{Policies and Resource Limits}
\label{app:setup-policies}

\paragraph{Drafts and costs.}
For each task, backbone and seed, we cache five independent
drafts from the same prompt. Each sums a row expression.
Agents discard invalid drafts and count duplicates as
separate votes. The full action set includes every legal
swap and single-field edit, even where drafts disagree.
Our agent fixes $S$ and its associated edits before the first
query. A query costs one call
and $\|c\|_1$ copies even with caching.

\paragraph{Question selection.}
Each round, Cubes~\citep{brancas2024cubes} samples up to
16 affordable unasked primitive queries uniformly without
replacement. It chooses the most even split of surviving
votes, allowing unanimity. Ties favor lower cost, then
lexicographic order. AskWise~\citep{liang2026askwise} asks
the first affordable separating query in this order and
stops when none remains. PlanPool~\citep{li2026planpool}
lets the backbone manage a queue of legal queries. It chooses
which queries to add, ask and discard.
Each policy removes contradicted drafts. At termination,
we group survivors by their predictions on all elementary
tests and select the earliest draft in a largest group.

\paragraph{Resampling and direct prediction.}
In our adaptation of R$^3$-SQL~\citep{han2026r3}, the first
time a reply eliminates all drafts, Cubes generates five
replacements from the transcript and keeps those consistent
with every reply. An empty final pool yields an abstention.
Direct column sums one numeric field chosen by the backbone
without feedback.

\paragraph{Ablations.}
The cell-wise control assigns zero to a cell that ties with
the reference and one to any other cell. Testing an interior cell
uses $R_{ij}+U_i+V_j$ and costs three copies. Swap only sets
single-field effects to zero. Fixed reference repeats the
full ratio search against the first nonzero effect with the
same trial order and confirmation rule. All variants cover
the same cells.

\paragraph{Inference.}
Four replicas each use two graphics processing units and
serve one episode at a time in bfloat16 without fine-tuning.
For seeds 0 through 4, we sample drafts with temperature
$0.7$ and top-$p$ $0.95$. We decode decisions greedily. We allow
65{,}536 input and output tokens combined, 512 local executions
and 300 seconds per episode, including initialization. Running
one draft on one table counts as one execution. The agent
stops before exceeding either service limit.

\SweepTable

\subsection{Scoring and Diagnostics}
\label{app:setup-scoring}

\paragraph{Rule pass rate.}
Following the test-suite principle of \citet{zhong2020suites},
we require all 96 predictions to be correct. Failed
construction, empty initial pools, uncovered cells, abstention,
recovery failure and timeouts score zero. We average over
five seeds per rule, then over rules.

For each dataset and backbone, the evaluator groups trials by
whether any initial draft passes the hidden suite (Tables~\ref{tab:transfer} and~\ref{tab:pools}(c)).
Table~\ref{tab:pools}(b) groups 7B trials by the number of
distinct nonzero absolute effects on the full grid. We compute
pass-rate differences on the same misses before rounding.

\paragraph{Gains and losses by draft coverage.}
For Figure~\ref{fig:pool}, we subtract the number of misses
that resampling solves from the number our agent solves.
On hits we reverse the subtraction to express the loss as a
positive count. We divide both counts by the total number
of blind trials and multiply by 100. The difference between
the two bars therefore equals the overall gain in percentage
points, even when the hit and miss groups differ in size.

\paragraph{Blind predictions.}
Table~\ref{tab:blind-diagnostics} uses the 7B blind trials
from Table~\ref{tab:transfer}. Label accuracy is the fraction of correct
answers across all pairs. Missing answers count as errors.
Mixed pass measures the full-suite pass rate among trials
that contain both ties and inequalities.
Each passing trial contributes 96 correct labels. The share
of correct labels from passing trials thus equals the suite
pass rate divided by pair accuracy
(Figure~\ref{fig:pair-accuracy}).

\paragraph{Numeric calibration.}
Once the agent commits to its predictions, the evaluator reveals
$f_{00}$ and the signed value of the first nonzero contrast
in grid order. We center predicted scores at the reference,
multiply by the ratio of true to predicted contrast and add
$f_{00}$. A zero denominator fails. For constant rules we
reveal only $f_{00}$ and require constant scores. Numeric
pass requires two correct totals on every pair. Our agent
passes 157 of 400 FDABench2 trials and 173 of 500
BIRD-Interact Lite trials.

\paragraph{Controlled effects.}
We cross three grid sizes ($2\times2$, $3\times3$, $4\times4$)
with two magnitude sets ($\{1\}$, $\{1,2\}$). For each combination,
we sample 100 rules with replacement. We draw each entry
of $(R,U,V)$ uniformly from zero and both signs of each specified
magnitude, conditioning on the exact magnitude set and $R\ne0$. We set $f_{00}=0$ in \eqref{eq:ard-decompose}.
All five drafts $i+kj$, $k=1,\ldots,5$, miss the interaction.
We test the same rules with and without cumulative limits,
keeping $B=3$.

\paragraph{Exact recovery.}
We disable early stopping ($s=0$), set $B=B_*$ and weight
each primitive direction and zero equally. For $d=2,3,4$ we
sweep $A=1,\ldots,4$, $2,\ldots,8$ and $2,\ldots,4$,
respectively. For $d=5,6$ we set $A=2$.

If $a$ of $n$ survivors predict a tie, GBS maximizes $a(n-a)$
over legal primitive queries. For singleton classes, EC$^2$
maximizes $a(n-a)/\|c\|_1$. Ties favor fewer copies, then
lexicographic order. Static asks every legal primitive query
with at most two nonzero entries of magnitude at most $A$.
Table~\ref{tab:recovery} reports costs to completion. For
$t$ calls and $2t$ copies, Table~\ref{tab:sweep} sets $t=6d$
and Figure~\ref{fig:budget} varies $t/d$ over $\{2,3,4,5,6,8,10\}$.

\paragraph{Accounting for the two limits.}
For each direction we record the number of queries needed
to finish and the sum of their copy costs. A direction
contributes to the calls-only rate if the first count is at
most $t$. It also contributes to the joint rate if the second
count is at most $2t$. In Figure~\ref{fig:query-traces}, an open
circle shows the cumulative cost that the next query would
incur. A blocked query consumes no copies.

\paragraph{Fixed-grid search.}
Table~\ref{tab:fixed-search} uses the trials with $d\le8$ from Table~\ref{tab:ablation}. All four policies share contrasts, tests and
limits of 24 calls and 48 copies ($A=2$, $B=3$). GBS and
EC$^2$ require a unique surviving direction. Local time
includes dictionary construction and excludes draft generation
and service latency. We measure peak resident memory in a
separate process per search.

\paragraph{Published SQL results.}
Table~\ref{tab:pools}(a) reproduces the five-draft results of
\citet[Table~2]{li2026dpc} on BIRD Mini-Dev~\citep{li2023bird}
and Spider 1.0 test~\citep{yu2018spider}. Execution accuracy
measures correctness on a single database. The selectors
use random choice, the first executable draft, a vote over
answers, multiple choice and dual-paradigm
consistency (DPC). The pool rate counts cases with at least
one correct execution.

\end{document}